\documentclass[10pt,twocolumn,letterpaper]{article}

\usepackage[pagenumbers]{cvpr}

\usepackage{amsmath}
\usepackage{amssymb}
\usepackage{booktabs}
\usepackage{float}
\usepackage{multirow}
\usepackage{graphicx}
\usepackage{microtype}
\usepackage{xcolor}
\usepackage{xspace}

\usepackage{cuted}
\usepackage{capt-of}
\usepackage{balance}

\definecolor{cvprblue}{rgb}{0.21,0.49,0.74}
\usepackage[pagebackref,breaklinks,colorlinks,allcolors=cvprblue]{hyperref}

\title{DAH-GS: Degradation-Aware Hyperspectral Gaussian Splatting from Compressive Spectral Measurements}

\author{
{\fontsize{10.5pt}{13pt}\selectfont
	Yuqiao He,
	Xiaoyan Liu,
	Jianxu Mao,
	Wenbin He\footnotemark[1],
	Ating Yin\footnotemark[1], 
	Caiping Liu,
	Yaonan Wang,
	Hui Zhang,
	Yurong Chen}\\
	{\fontsize{10.5pt}{13pt}\selectfont Hunan University, Changsha, China}\\
}

\begin{document}
\raggedbottom
\maketitle
{
\renewcommand{\thefootnote}{\fnsymbol{footnote}}
\footnotetext[1]{Corresponding authors (hwenbin@hnu.edu.cn, atingyin@hnu.edu.cn).}
}

\setlength{\abovedisplayskip}{6pt plus 2pt minus 1pt}
\setlength{\belowdisplayskip}{6pt plus 2pt minus 1pt}

\begin{strip}
	\vspace{-17mm}
	\centering
	\includegraphics[width=\textwidth]{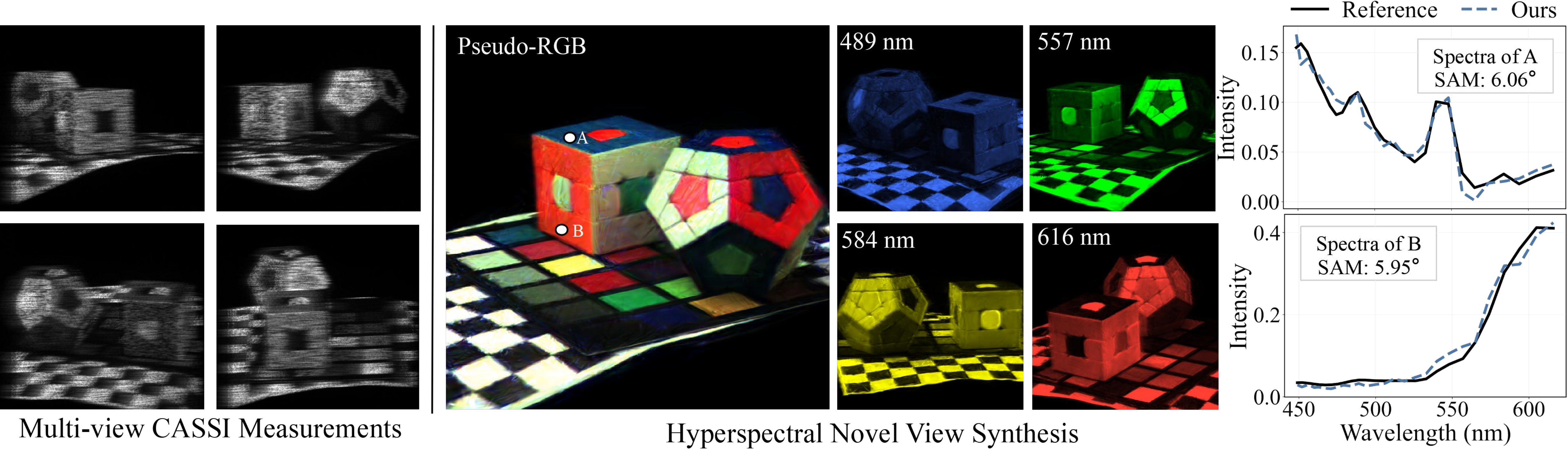}
	\captionsetup{hypcap=false}
	\captionof{figure}{Our method directly reconstructs a hyperspectral 3D representation from multi-view CASSI measurements. We visualize novel-view renderings in pseudo-RGB and at selected wavelengths, and compare the recovered spectra with spectrometer references.}
	\label{fig:R1}
\end{strip}

\begin{abstract}

Hyperspectral novel-view synthesis (HNVS) learns 3D scene representations with wavelength-dependent appearance from multi-view hyperspectral images (HSIs), which are often time-consuming to acquire. Coded aperture snapshot spectral imaging (CASSI) enables rapid HSI acquisition through compressive measurements. However, independent per-view HSI reconstruction is inherently ill-posed and sensitive to imaging model mismatch. For multi-view CASSI, a shared 3D representation can exploit cross-view consistency to jointly constrain scene reconstruction and degradation estimation. Motivated by this, we present Degradation-Aware Hyperspectral Gaussian Splatting (DAH-GS), which directly learns a hyperspectral 3D Gaussian representation from multi-view CASSI measurements. Specifically, DAH-GS incorporates the CASSI forward model to optimize the shared 3D representation without per-view HSI reconstruction. Additionally, DAH-GS jointly estimates global imaging parameters and frame-wise geometric corrections to account for calibration errors and perturbations during acquisition. We build a real CASSI system and evaluate DAH-GS on synthetic and real data. Experiments demonstrate that our method achieves high-quality HNVS even under time-varying geometric perturbations. The estimated imaging parameters can also be plugged into existing CASSI reconstruction methods to improve reconstruction quality. The code and dataset will be released upon publication.

\end{abstract}

\section{Introduction}
\label{sec:introduction}

Novel-view synthesis (NVS) aims to synthesize images at novel viewpoints by learning a 3D scene representation from posed images. Recent advances in neural rendering, such as Neural Radiance Fields (NeRF)~\cite{mildenhall2021nerf} and 3D Gaussian Splatting (3DGS)~\cite{kerbl20233d}, have enabled high-quality view synthesis, supporting applications in immersive visualization~\cite{xu2023vr}, medical imaging~\cite{li2024endosparse} and robotic perception~\cite{qureshi2025splatsim}. Conventional NVS methods primarily focus on RGB images, which capture only limited spectral information. In contrast, hyperspectral imaging captures rich spectral information, enabling finer-grained material characterization~\cite{hong2026hyperspectral, tran2026medical, raghav2026hyperspectral, ma2026fast}. Recent methods have extended NeRF and 3DGS to hyperspectral novel-view synthesis (HNVS), supporting spectral analysis from arbitrary viewpoints~\cite{chen2024hyperspectral,thirgood2025hypergs,perez2025unmix,narayanan2026diffusion,kim2023neural}. However, these methods typically require multi-view hyperspectral images (HSIs), which are time-consuming to acquire with conventional scanning-based imaging systems.

Coded aperture snapshot spectral imaging (CASSI)~\cite{wagadarikar2008single} offers a promising alternative for efficient HSI acquisition. By modulating and dispersing incoming light, CASSI compresses an HSI into a single two-dimensional measurement, without spatial or spectral scanning~\cite{wagadarikar2009video}. This capability makes CASSI particularly suitable for rapid multi-view acquisition~\cite{cai2026exploring}. Despite this advantage, recovering HSIs from such compressive measurements is inherently ill-posed~\cite{cai2022mask}. Various reconstruction methods have been developed to address this inverse problem ~\cite{cai2022mask,chen2025lctc,zhang2024dual}. For HNVS, a straightforward approach is to reconstruct HSIs independently for each viewpoint and subsequently learn a 3D scene representation~\cite{si2025ctisnerf}. However, such a two-stage pipeline introduces substantial computational overhead and may propagate reconstruction errors into the learned 3D representation.

In addition, imaging model mismatch poses a practical challenge for real CASSI systems~\cite{arguello2013higher, song2022high, lei2025high, he2026sgde,yang2026inversenet,tian2026cpu}. Conventional CASSI reconstruction methods typically rely on a pre-calibrated and fixed imaging operator. However, residual calibration errors may persist, while mechanical vibrations during multi-view acquisition can introduce time-varying geometric perturbations. These discrepancies can degrade reconstruction quality, but calibrating the system for every frame is extremely time-consuming and impractical.  Although recent methods~\cite{he2026sgde, dong2023residual,tian2026cpu} can estimate degradation from individual measurements, such single-frame estimation becomes unreliable under severe perturbations.

However, multi-view acquisition also provides an opportunity to address these challenges. A shared 3D representation can exploit cross-view consistency to jointly constrain ill-posed scene reconstruction and degradation estimation. 

Motivated by this, we present Degradation-Aware Hyperspectral Gaussian Splatting (DAH-GS) for HNVS from multi-view CASSI measurements. Specifically, DAH-GS projects rendered HSIs into the CASSI measurement domain, allowing a shared low-rank Gaussian representation to be optimized directly against captured measurements. It jointly learns a shared mask for global imaging mismatch and estimates frame-wise corrections for mask alignment and dispersion direction. Our contributions are threefold:

\begin{itemize}
	\item To the best of our knowledge, we propose the first end-to-end framework for HNVS that directly learns a hyperspectral 3D representation from multi-view CASSI measurements, without per-view HSI reconstruction.
			
	\item We develop a degradation-aware optimization strategy that jointly optimizes the scene representation, global imaging parameters, and frame-wise corrections, improving the robustness of HNVS to imaging model mismatch.
	
	\item  We build a real CASSI system and collect the first real-world CASSI dataset for HNVS. Experiments demonstrate that DAH-GS achieves high-quality HNVS even under time-varying geometric perturbations,  highlighting the promise of CASSI for efficient hyperspectral 3D reconstruction. Moreover, the estimated imaging parameters can also be plugged into existing CASSI reconstruction methods to improve reconstruction quality.

\end{itemize}

\section{Related Work}
\label{sec:related_work}

\subsection{Spectral Novel-View Synthesis}

Spectral novel-view synthesis extends neural scene representations beyond RGB to model wavelength-dependent appearance, primarily through NeRF-based and 3DGS-based approaches. NeRF-based methods, such as HS-NeRF~\cite{chen2024hyperspectral}, model spectral radiance and transmittance, while SpectralNeRF~\cite{li2024spectralnerf} and SS-NeRF~\cite{li2025ss} investigate physically based spectral rendering. NeSpoF~\cite{kim2023neural} further incorporates polarization information. Spec-NeRF~\cite{li2024spec} jointly estimates multispectral radiance fields and camera spectral sensitivities from filtered RGB images, while UnMix-NeRF~\cite{perez2025unmix} introduces spectral unmixing for material-aware view synthesis. X-NeRF~\cite{poggi2022cross} and MultimodalStudio~\cite{lincetto2025multimodalstudio} explore neural rendering across heterogeneous imaging modalities.

Compared with NeRF-based approaches, 3DGS-based methods enable faster spectral rendering. MS-Splatting~\cite{meyer2025multi} leverages shared neural features across spectral bands. HyperGS~\cite{thirgood2025hypergs} employs compact latent features for hyperspectral rendering, while DD-HGS~\cite{narayanan2026diffusion} incorporates diffusion-based denoising to improve spectral fidelity. However, acquiring such multi-view HSIs is often time-consuming, making data acquisition a key bottleneck for practical HNVS.

\subsection{CASSI Reconstruction}

CASSI reconstruction aims to recover HSIs from compressive measurements. Traditional model-based methods employ handcrafted priors, such as sparsity~\cite{arguello2013fast} and total variation~\cite{yuan2016generalized}, while deep learning methods leverage attention mechanisms~\cite{meng2020end, cai2022mask, cai2022coarse,yao2024specat}, low-rank modeling~\cite{zhang2021learning,huang2026lrdun}, deep unfolding~\cite{zhang2024dual, li2023pixel,dong2023residual,wu2024latent}, and Mamba-based architectures~\cite{qin2025detail, meng2025sp3ctralmamba, shi2026lightweight} to improve reconstruction quality. Self-supervised approaches~\cite{meng2021self, he2026sgde, chen2025lctc, liu2025ddip} further exploit measurement consistency to reduce reliance on paired training data. Recent video-level methods~\cite{zeng2026temporal,cai2026exploring} also leverage spatiotemporal correlations across consecutive measurements to improve spectral reconstruction.

Several methods have been developed to address imaging model mismatch in CASSI.  RDLUF~\cite{dong2023residual} learns residual corrections to the imaging operator, while CA-CPU~\cite{tian2026cpu} incorporates residual mask calibration into deep unfolding. SGDE~\cite{he2026sgde} explicitly estimates affine mask misalignment alongside HSI reconstruction. These methods primarily focus on single-frame HSI reconstruction. In contrast, DAH-GS leverages a shared 3D scene representation to jointly optimize imaging parameters across multiple views.

\subsection{NVS from Compressive Measurements}
Recent studies have explored learning 3D scene representations directly from snapshot compressive imaging (SCI) measurements. SCINeRF~\cite{li2024scinerf} incorporates the temporal SCI imaging model into NeRF optimization, jointly recovering a 3D scene representation and camera motion from a single compressive measurement. SCI-Gaussian~\cite{li2025sci} extends this approach to 3DGS for more efficient reconstruction and rendering. SCIGaussian-D~\cite{li2026scigaussian} further extends SCI-based 3D reconstruction to dynamic scenes using learnable deformation fields. However, these methods focus on temporal SCI and do not explicitly address hardware mismatch.

CTISNeRF~\cite{si2025ctisnerf} explores HNVS using a computed tomography imaging spectrometer (CTIS). It first reconstructs per-view HSIs using a pretrained network and then uses them to supervise NeRF training. However, this two-stage pipeline requires paired HSI training data, which are difficult to acquire in real-world settings. Thus, DAH-GS instead enables end-to-end HNVS from CASSI measurements.

\section{Preliminaries}
\label{sec:preliminaries}

\subsection{3D Gaussian Splatting}
\label{sec:preliminaries_3dgs}

3D Gaussian Splatting (3DGS)~\cite{kerbl20233d} represents a scene as a collection of anisotropic 3D Gaussian primitives. Each Gaussian is characterized by a 3D position $\boldsymbol{\mu}_i$, covariance matrix $\boldsymbol{\Sigma}_i$, opacity $o_i$, and appearance features $\mathbf{c}_i$. The spatial distribution of the $i$-th Gaussian is defined as
\begin{equation}
	G_i(\mathbf{x}) =
	\exp\left(
	-\frac{1}{2}
	(\mathbf{x}-\boldsymbol{\mu}_i)^\top
	\boldsymbol{\Sigma}_i^{-1}
	(\mathbf{x}-\boldsymbol{\mu}_i)
	\right).
\end{equation}
The covariance is parameterized using rotation and scaling matrices and projected onto the image plane as
\begin{equation}
	\begin{aligned}
		\boldsymbol{\Sigma}_i &=
		\mathbf{R}_i\mathbf{S}_i\mathbf{S}_i^\top\mathbf{R}_i^\top,\\
		\boldsymbol{\Sigma}'_i &=
		\mathbf{J}_i\mathbf{W}\boldsymbol{\Sigma}_i
		\mathbf{W}^\top\mathbf{J}_i^\top,
	\end{aligned}
\end{equation}
where $\mathbf{R}_i$ and $\mathbf{S}_i$ denote the rotation and scaling matrices, $\mathbf{W}$ is the world-to-camera rotation, and $\mathbf{J}_i$ is the Jacobian of perspective projection. The opacity contribution of the projected Gaussian at pixel $\mathbf{u}$ is
\begin{equation}
	\alpha_i(\mathbf{u}) =
	o_i\exp\left(
	-\frac{1}{2}
	(\mathbf{u}-\boldsymbol{\mu}'_i)^\top
	{\boldsymbol{\Sigma}'_i}^{-1}
	(\mathbf{u}-\boldsymbol{\mu}'_i)
	\right),
\end{equation}
where $\boldsymbol{\mu}'_i$ denotes the projected Gaussian center. The final pixel color is obtained through depth-ordered alpha compositing:
\begin{equation}
	\hat{\mathbf{I}}(\mathbf{u}) =
	\sum_{i=1}^{N}
	\mathbf{c}_i(\mathbf{d})\,
	\alpha_i(\mathbf{u})
	\prod_{j=1}^{i-1}
	\left(1-\alpha_j(\mathbf{u})\right),
	\label{eq:alpha_compositing}
\end{equation}
where $N$ denotes the number of contributing Gaussians sorted by depth, and $\mathbf{c}_i(\mathbf{d})$ represents the view-dependent color, modeled using spherical harmonics.

\subsection{Coded Aperture Snapshot Spectral Imaging}
\label{sec:preliminaries_cassi}

Coded aperture snapshot spectral imaging (CASSI)~\cite{wagadarikar2008single} captures an HSI in a single exposure through spatial modulation and spectral dispersion. Let $\mathbf{X}\in\mathbb{R}^{H\times W\times C}$ denote a hyperspectral cube with $C$ spectral bands, and $\mathbf{M}\in\mathbb{R}^{H\times W}$ denote the coded aperture mask. Each spectral band is first modulated by the mask:
\begin{equation}
	\mathbf{Z}_c = \mathbf{X}_c \odot \mathbf{M},
\end{equation}
where $\mathbf{X}_c$ denotes the $c$-th spectral band and $\odot$ represents element-wise multiplication.
The modulated bands are then shifted horizontally according to their wavelengths:
\begin{equation}
	\widetilde{\mathbf{Z}}_c(u_x,u_y)
	= \mathbf{Z}_c(u_x-sc,u_y),
\end{equation}
where $s$ denotes the spatial displacement between adjacent spectral bands. The detector then integrates all dispersed bands into a single two-dimensional measurement:
\begin{equation}
	\mathbf{Y}
	= \sum_{c=0}^{C-1}
	\widetilde{\mathbf{Z}}_c + \mathbf{E},
\end{equation}
where $\mathbf{E}$ represents measurement noise.

\section{Method}
 \begin{figure*}[h]
	\centering
	\includegraphics[width=1.0\linewidth]{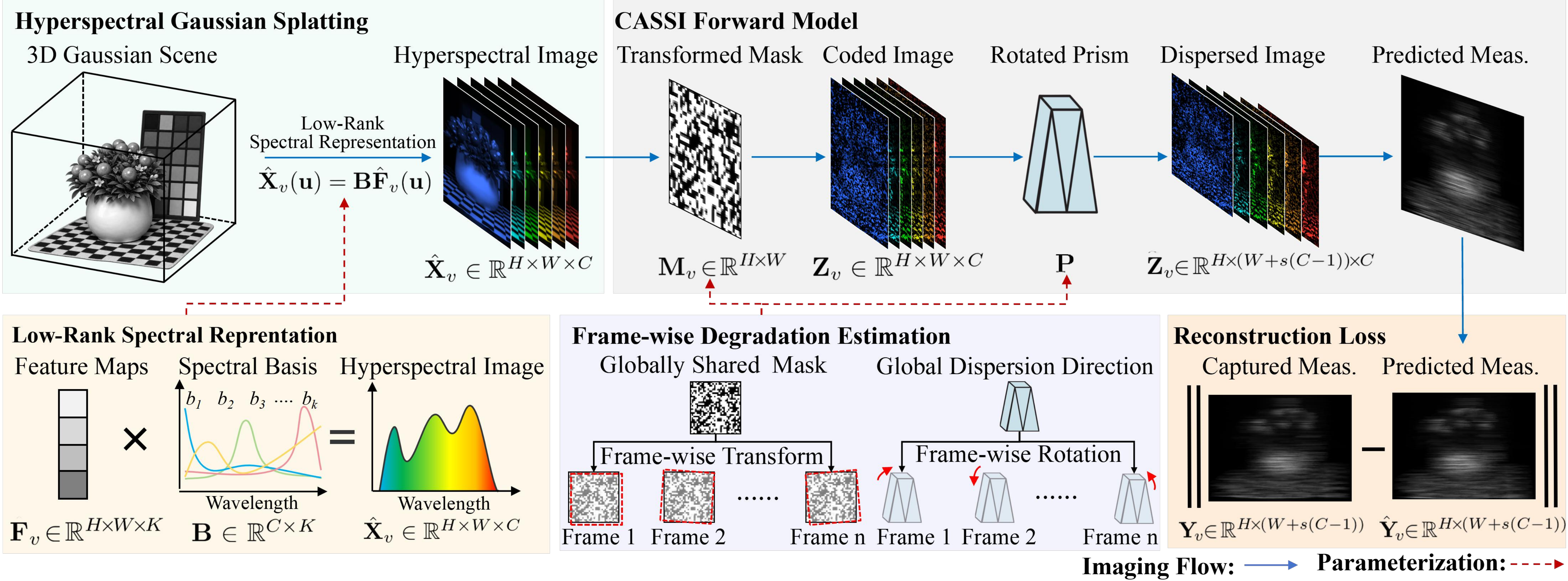}
	\caption{
		Overview of DAH-GS. A 3D Gaussian scene with a low-rank spectral representation is rendered at each training viewpoint and projected through a degradation-aware CASSI forward model. The scene representation and degradation parameters, including globally shared imaging parameters and frame-wise perturbations, are jointly optimized by minimizing the discrepancy between predicted and captured measurements.}
	\label{fig:framework}
\end{figure*}
Given multi-view CASSI measurements $\{\mathbf{Y}_v\}_{v=1}^{V}$ and corresponding camera poses $\{\mathbf{P}_v\}_{v=1}^{V}$, DAH-GS directly learns a shared hyperspectral 3D Gaussian representation without requiring per-view HSI reconstruction. As illustrated in \cref{fig:framework}, the Gaussian scene is rendered as low-dimensional feature maps, which are expanded into HSIs through a shared spectral basis. Each rendered HSI is then projected into the measurement domain through a degradation-aware CASSI model, which accounts for globally shared imaging parameters and frame-wise geometric corrections. By minimizing the discrepancy between predicted and captured measurements across multiple viewpoints, DAH-GS jointly optimizes the scene representation and imaging parameters.

\subsection{Low-Rank Spectral Representation}
\label{sec:hyperspectral_representation}

Conventional 3DGS~\cite{kerbl20233d} models scene appearance using RGB color features. To represent wavelength-dependent appearance, a straightforward approach is to assign a $C$-dimensional spectral vector to each Gaussian. However, this increases storage and computational costs, particularly for high-dimensional hyperspectral data. We therefore adopt a low-rank spectral representation.

Specifically, each Gaussian $i$ has $K$-dimensional view-dependent features $\mathbf{a}_i(\mathbf{d})\in\mathbb{R}^{K}$, modeled using spherical harmonics, where $K\ll C$. A learnable spectral basis $\mathbf{B}\in\mathbb{R}^{C\times K}$ is shared across all Gaussians and constrained by
\begin{equation}
	B_{c,k}\geq 0,\qquad
	\sum_{k=1}^{K}B_{c,k}=1,
	\quad \forall c.
	\label{eq:spectral_basis_constraint}
\end{equation}
For each viewpoint $v$, the Gaussian coefficients are rendered into a nonnegative $K$-channel feature map $\hat{\mathbf{F}}_v\!\in\!\mathbb{R}^{H\!\times \!W\!\times\!K}$ using the alpha-compositing process in \cref{eq:alpha_compositing}. The rendered HSI $\hat{\mathbf{X}}_v\!\in\!\mathbb{R}^{H\times \!W\!\times\!C}$ is obtained through: %
\begin{equation}
	\hat{\mathbf{X}}_v(\mathbf{u})
	= \mathbf{B}\hat{\mathbf{F}}_v(\mathbf{u}).
	\label{eq:spectral_expansion}
\end{equation}
The latent spectral decomposition is generally non-unique, but this ambiguity does not affect the recovered spectra.

\subsection{Degradation-Aware CASSI Model}
\label{sec:degradation_model}

To account for global calibration errors and dynamic perturbations, we model the CASSI sensing operator with a shared mask and frame-wise geometric corrections.

Since spatial response variations and coded-aperture modulation both act multiplicatively, they can be jointly represented by an effective mask $\mathbf{M}$. We therefore learn $\mathbf{M}$ from scratch under a nonnegativity constraint, without requiring prior mask calibration. For each viewpoint $v$, the view-specific mask $\mathbf{M}_v$ is obtained through applying an in-plane translation $\mathbf{t}_v=(t_v^x,t_v^y)$ and rotation $\rho_v$:
\begin{equation}
	\mathbf{M}_v(\mathbf{u})
	= \mathbf{M}\left(
	\mathbf{R}(\rho_v)^\top(\mathbf{u}-\mathbf{t}_v)
	\right),
	\label{eq:mask_warp}
\end{equation}
where $\mathbf{u}$ denotes the pixel coordinate relative to the mask center and $\mathbf{R}(\rho_v)$ is the 2D rotation matrix.

The dispersion direction for each viewpoint \(v\) is parameterized as $\theta_v = \theta_{\mathrm{ref}}+\Delta\theta_v,$ where $\theta_{\mathrm{ref}}$ is the globally shared reference dispersion angle and $\Delta\theta_v$ is the frame-wise offset. The resulting spectral dispersion is modeled as
\begin{equation}
	\widetilde{\mathbf{Z}}_{v,c}(u_x,u_y)
	= \mathbf{Z}_{v,c}
	(u_x-sc,u_y-sc\tan\theta_v),
	\label{eq:angular_dispersion}
\end{equation}
where $\mathbf{Z}_{v,c}=\hat{\mathbf{X}}_{v,c}\odot\mathbf{M}_v$ and $s$ denotes the horizontal displacement between adjacent spectral bands. 

The predicted CASSI measurement is then obtained by summing the dispersed bands:
\begin{equation}
	\hat{\mathbf{Y}}_v
	= \sum_{c=0}^{C-1}
	\widetilde{\mathbf{Z}}_{v,c}.
	\label{eq:cassi_prediction}
\end{equation}

\subsection{Joint Optimization}
\label{sec:optimization}

We jointly optimize the Gaussian representation and degradation parameters by minimizing the discrepancy between predicted and captured CASSI measurements:
\begin{equation}
	\mathcal{L}_{\mathrm{meas}}
	= \sum_{v=1}^{V}
	\left\|
	\hat{\mathbf{Y}}_v-\mathbf{Y}_v
	\right\|_1,
	\label{eq:measurement_loss}
\end{equation}
where $\|\cdot\|_1$ denotes the L1 norm. The optimization updates the Gaussian parameters, shared spectral basis, effective mask, and frame-wise geometric corrections.

Joint optimization introduces redundancy in the geometric parameterization. To reduce this redundancy, we recenter the frame-wise corrections during optimization. Mean mask transformations are absorbed into the shared mask, and the mean dispersion offset is added to the reference angle.

The learned mask captures both coded-aperture modulation and spatial response variations. To separate the spatial gain, we exploit the locally consistent statistics of the randomly generated mask. Specifically, we compute the 85th percentile within each $16\times16$ region of the nonnegative learned mask, followed by bilinear interpolation and unit-mean normalization to obtain a gain map $\mathbf{G}$. The estimated spatial gain is then applied to each rendered HSI to obtain the final output: $
	\hat{\mathbf{X}}_{v,c}^{\mathrm{out}}
	= \mathbf{G}\odot\hat{\mathbf{X}}_{v,c}.
	\label{eq:spatial_gain}
$

Further analysis of parameter identifiability and multi-view constraints is provided in supplementary \cref{sec:supp_identifiability}.

\section{Experiments}
\label{sec:experiments}

\subsection{Experimental Setup}
\label{sec:experimental_setup}

\begin{figure}
	\centering
	\includegraphics[width=1.0\linewidth]{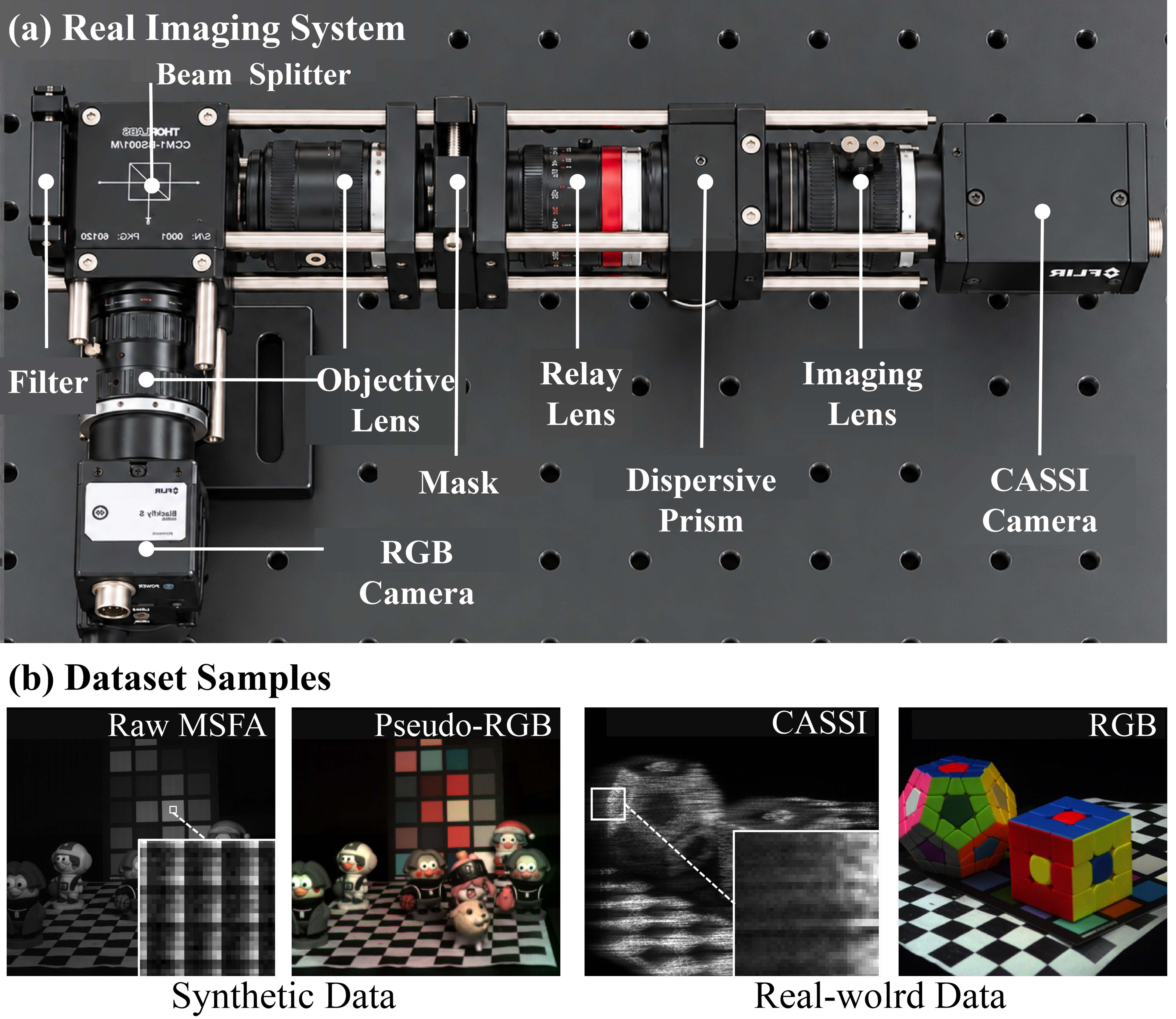}
	\caption{Real imaging system and dataset samples.}
	\label{fig:system}
\end{figure}

Existing datasets present several limitations for evaluating CASSI-based HNVS: MS-Splatting~\cite{meyer2025multi} and MultimodalStudio~\cite{lincetto2025multimodalstudio} provide only 7 and 8 spectral channels, respectively; NeSpoF~\cite{kim2023neural} relies on partly synthetic material spectra; and HS-NeRF~\cite{chen2024hyperspectral} exhibits sensor-specific noise, which would introduce additional uncertainties for CASSI evaluation. As shown in \cref{fig:system}, we construct synthetic and real-world datasets for CASSI-based HNVS evaluation. Each scene contains 200 training views and 50 held-out views for novel-view evaluation.

\begin{table*}[!t]
	\centering
	\caption{Quantitative comparison of hyperspectral NVS across different spectral configurations. HNVS is evaluated on held-out views, with results averaged over six scenes. Bold and underlined values indicate the best and second-best non-oracle results, respectively.}
	\label{tab:two_stage_comparison}
	\small
	\setlength{\tabcolsep}{3.0pt}
	\renewcommand{\arraystretch}{0.8}
	\begin{tabular}{cc|cccccccccc}
			\toprule
			\multirow{2}{*}{Method} & \multirow{2}{*}{Type}
			& \multicolumn{3}{c}{28 bands}
			& \multicolumn{3}{c}{26+2 bands}
			& \multicolumn{3}{c}{15 bands}
			& \multirow{2}{*}{Total Time $\downarrow$} \\
			\cmidrule(lr){3-5}\cmidrule(lr){6-8}\cmidrule(lr){9-11}
			& & PSNR $\uparrow$ & SSIM $\uparrow$ & SAM $\downarrow$
			& PSNR $\uparrow$ & SSIM $\uparrow$ & SAM $\downarrow$
			& PSNR $\uparrow$ & SSIM $\uparrow$ & SAM $\downarrow$ & \\
			\midrule
			GAP-TV~\cite{yuan2016generalized} + GS & Two-stage
			& 21.70 & 0.746 & 10.83
			& 18.64 & 0.617 & 20.26
			& 23.21 & 0.823 & 10.88 & 12.02 min \\
			LCTC~\cite{chen2025lctc} + GS & Two-stage
			& 28.65 & 0.908 & 6.53
			& \underline{29.07} & \underline{0.915} & \underline{6.49}
			& \underline{30.11} & \underline{0.931} & \underline{5.49}
			& 256.62 min \\
			DPU~\cite{zhang2024dual} + GS & Two-stage
			& 29.64 & 0.922 & 6.65
			& 15.98 & 0.580 & 30.58
			& N/A & N/A & N/A & 11.71 min \\
			LRDUN~\cite{huang2026lrdun} + GS & Two-stage
			& \underline{29.96} & \textbf{0.927} & \underline{6.31}
			& 19.48 & 0.657 & 17.38
			& N/A & N/A & N/A & \underline{11.31 min} \\
			Ours & End-to-end
			& \textbf{30.93} & \underline{0.923} & \textbf{6.20}
			& \textbf{31.07} & \textbf{0.920} & \textbf{6.24}
			& \textbf{31.74} & \textbf{0.939} & \textbf{5.31}
			& \textbf{6.97 min} \\
			\cmidrule(lr){1-12}
			HSI + GS & Oracle
			& 32.48 & 0.965 & 4.35
			& 32.73 & 0.966 & 4.50
			& 32.45 & 0.964 & 4.23 & 12.03 min \\
			\bottomrule
	\end{tabular}
\end{table*}

\begin{figure*}[!t]
	\centering
	\includegraphics[width=1.0\linewidth]{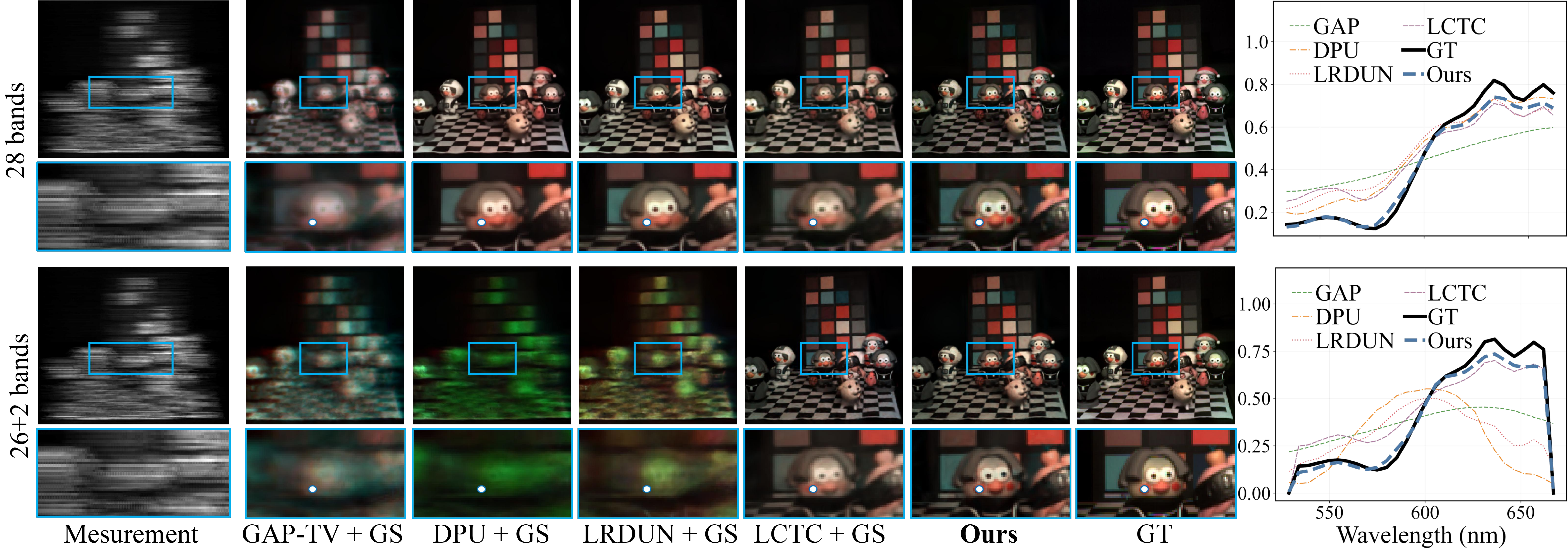}
	\caption{Qualitative comparison under two spectral configurations: 28 bands (top) and 26+2 bands (bottom).}
	\label{fig:s1}
\end{figure*}

\paragraph{Synthetic Datasets.}
We collected six multi-view multispectral scenes (S1-S6) using a multispectral filter array (MSFA) camera, with a spatial resolution of 256$\times$256 pixels and 15 spectral bands spanning 534–662 nm. We consider three spectral configurations: (1) the original 15 bands, (2) 28 bands obtained by spectral resampling to match the standard configuration of existing CASSI reconstruction methods~\cite{chen2025lctc, zhang2024dual, huang2026lrdun, he2026sgde}, and (3) 26+2 bands formed by adding two zero-valued boundary bands to the resampled 26-band spectra. The latter evaluates robustness to changes in spectral-band distributions. Synthetic CASSI measurements are generated with a dispersion step of $s=2$ pixels per spectral band.

\paragraph{Real-world Datasets.}
We built a CASSI system that captures 27 spectral bands from 449 to 616 nm, with a measurement resolution of 595$\times$543 pixels. We captured five scenes (R1-R5): three under normal acquisition conditions and two with geometric perturbations introduced by slight mechanical disturbances during acquisition. However, obtaining ground-truth (GT) perturbation parameters is impractical in this setting, as frame-wise calibration would interrupt acquisition and potentially alter the hardware alignment. For each scene, we also acquired point-wise reference spectra using an APT-1010 spectrometer to evaluate spectral accuracy.

\paragraph{Evaluation Metrics.}
For synthetic experiments, we measure reconstruction quality on held-out views using peak signal-to-noise ratio (PSNR), structural similarity index measure (SSIM), and spectral angle mapper (SAM). Due to the global scale ambiguity between the learned mask and scene intensity, we apply global intensity alignment with reference HSIs before evaluation.  Degradation estimation is assessed on training views using mask translation error (MTE), mask rotation error (MRE), and dispersion angle error (DAE). MTE is the mean Euclidean translation error in pixels, while MRE and DAE are mean absolute angular errors in degrees. For real-world experiments, we compare rendered pseudo-color images with RGB references and evaluate spectral accuracy using point-wise SAM.

\paragraph{Implementation Details.}
DAH-GS is implemented in PyTorch and trained on an NVIDIA RTX 5070 Ti Laptop GPU (12 GB). We set the spectral rank to \(K=8\), while the densification strategy, number of optimization iterations, and other training settings follow the original 3DGS~\cite{kerbl20233d}. The shared mask is uniformly initialized to 0.5 and optimized from scratch. Camera poses and an initial sparse point cloud are estimated from RGB images using COLMAP~\cite{schonberger2016sfm}. The RGB images are not used during subsequent optimization, which relies solely on CASSI measurements. Additional details are provided in the supplementary \cref{sec:supp_implementation}.

\subsection{Comparison with Two-Stage Reconstruction}
\label{sec:two_stage_comparison}

We compare DAH-GS with two-stage methods based on model-based GAP-TV~\cite{yuan2016generalized}, self-supervised LCTC~\cite{chen2025lctc}, and supervised DPU~\cite{zhang2024dual} and LRDUN~\cite{huang2026lrdun}. These methods first reconstruct per-view HSIs and then train the same hyperspectral Gaussian backbone. We include HSI+GS as an oracle reference trained with GT HSIs. We evaluate three spectral configurations: 28, 26+2, and 15 bands. Supervised methods are evaluated using publicly available model weights without fine-tuning to assess their adaptability to the unseen configurations. For two-stage baselines, total runtime includes both HSI reconstruction and GS training (28-band setting).

As shown in \cref{tab:two_stage_comparison}, DAH-GS achieves the highest PSNR and lowest SAM among non-oracle methods under all three spectral configurations. Under the 28-band setting, it outperforms LRDUN+GS by 0.97 dB in PSNR, with slightly lower SSIM. Under the 26+2-band setting, supervised methods exhibit substantial performance degradation, while their fixed spectral dimensionality prevents direct application to the native 15-band setting. In contrast, DAH-GS and the self-supervised LCTC+GS remain stable across all three configurations. Compared with LCTC+GS, DAH-GS consistently achieves higher PSNR, higher SSIM, and lower SAM, while reducing total runtime from 256.62 to 6.97 minutes (37$\times$). \Cref{fig:s1} further shows that both LCTC+GS and DAH-GS produce visually plausible renderings, whereas the supervised methods exhibit noticeable distortions under the 26+2-band setting.

\subsection{Imaging Operator Comparison}
\label{sec:imaging_strategies}

To assess the effects of spatial coding and sensing-operator design, we compare six variants under the 28-band setting. Prism-Only removes the mask while retaining spectral dispersion, analogous to~\cite{baek2017prism}. CASSI-Fixed uses the GT mask and dispersion parameters, which remain fixed during optimization. CASSI-PSF additionally incorporates point spread function (PSF) modeling, while CASSI-Global jointly learns a shared mask and global dispersion direction. CASSI-Frame (DAH-GS) further models frame-wise perturbations in mask alignment and dispersion direction. Free-$\Phi$ directly learns an unconstrained spectral modulation tensor. 

As shown in \cref{tab:imaging_strategy_comparison}, CASSI-based models substantially outperform Prism-Only, demonstrating the importance of spatial coding for spectral recovery. Compared with Prism-Only, CASSI-Frame (our method) improves PSNR by 6.90 dB and reduces SAM from 14.07$^\circ$ to 6.20$^\circ$. CASSI-PSF performs worse than CASSI-Frame. Despite its greater flexibility, Free-$\Phi$ achieves lower PSNR and higher SAM than CASSI-Fixed, highlighting the importance of physical constraints. Although CASSI-Fixed uses the nominal sensing operator, CASSI-Frame achieves better NVS performance. This improvement can be partly attributed to residual spatial response errors in the MSFA data, which can be compensated for by the learned effective mask. Applying the spatial gain estimated by CASSI-Frame improves CASSI-Fixed from 27.67 to 30.70 dB (see supplementary \cref{sec:Residual_Error}). Finally, CASSI-Frame achieves comparable performance to CASSI-Global, indicating that frame-wise modeling does not noticeably compromise HNVS quality.

\begin{figure}[!t]
	\centering
	\includegraphics[width=1.0\linewidth]{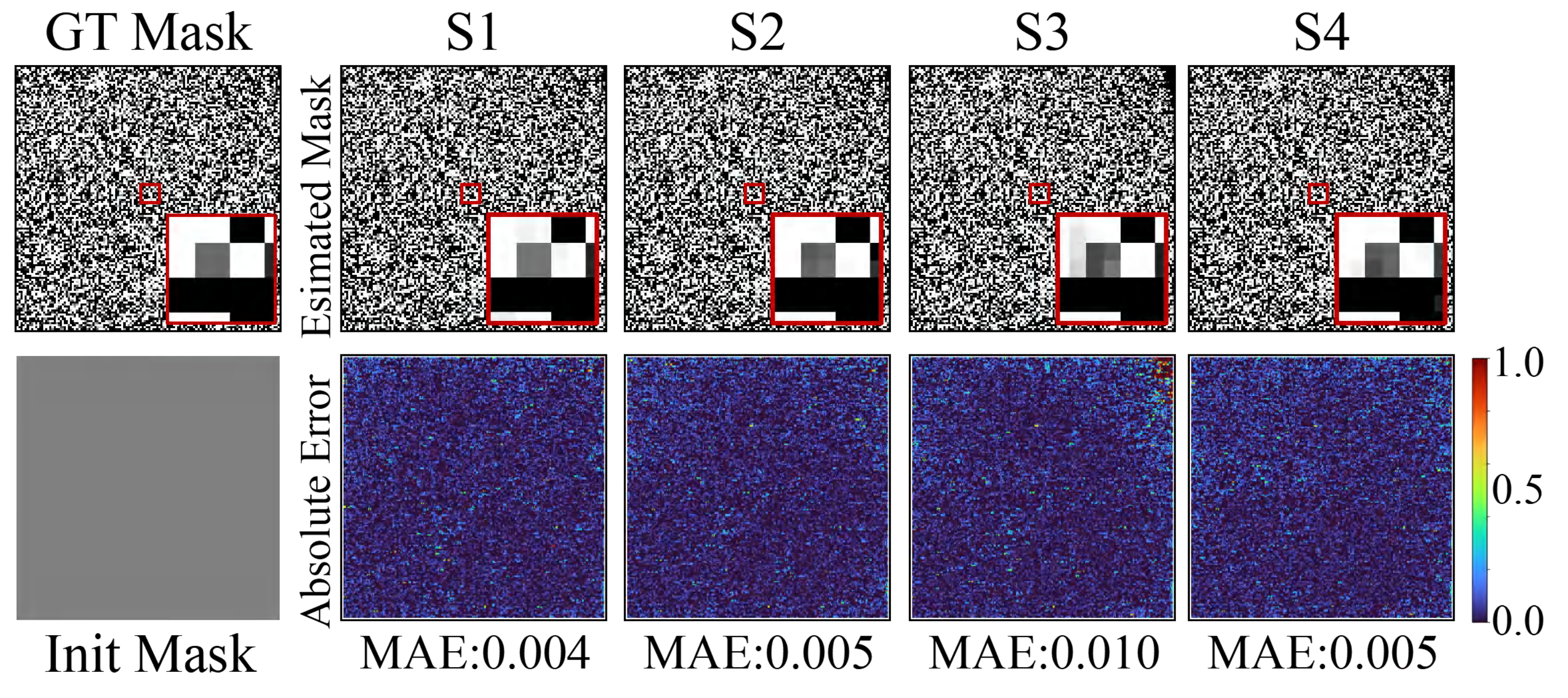}
	\caption{Mask estimation by DAH-GS across different scenes. }
	\label{fig:s3}
\end{figure}

\Cref{fig:s3} evaluates the accuracy of mask estimation by CASSI-Frame. Even when optimized from scratch, all recovered masks closely match the GT mask (MAE: 0.004–0.010), demonstrating stable estimation across different scenes.

\begin{table}[!t]
    \centering
   \small
    \caption{Comparison of imaging-operator parameterizations. }
    \label{tab:imaging_strategy_comparison}
    \setlength{\tabcolsep}{3pt}
	\renewcommand{\arraystretch}{0.80}
    \begin{tabular}{c|cccc}
        \toprule
        Configuration & PSNR $\uparrow$ & SSIM $\uparrow$ & SAM $\downarrow$ & Train Time$\downarrow$ \\
        \midrule
        Prism-Only & 24.03 & 0.800 & 14.07 & \underline{5.00} min\\
        CASSI-Fixed & 27.67 & 0.876 & 7.60 & 5.47 min\\
        CASSI-PSF & 27.57 & 0.875 & 7.71 & 6.32 min\\
        CASSI-Global & \textbf{30.98} & \textbf{0.923} & \textbf{6.19} & 6.07 min\\
        CASSI-Frame (Ours) & \underline{30.93} & \textbf{0.923} & \underline{6.20} & 6.97 min\\
        Free-$\Phi$ & 26.82 & \underline{0.910} & 8.99 & \textbf{4.87} min\\
        \midrule
        HSI + GS & 32.48 & 0.965 & 4.35 & 12.03 min\\
        \bottomrule
    \end{tabular}
\end{table}

\subsection{Degradation Estimation}
\label{sec:degradation_experiments}
\begin{table}[!t]
    \centering
    \caption{Hyperspectral novel-view synthesis and degradation estimation under controlled frame-wise perturbations.}
    \label{tab:degradation_estimation}
    \setlength{\tabcolsep}{1.0pt}
    \renewcommand{\arraystretch}{0.9}
    \resizebox{\columnwidth}{!}{%
    \begin{tabular}{cc|ccc|ccc}
        \toprule
        \multirow{2}{*}{Perturbation} & \multirow{2}{*}{Method}
        & \multicolumn{3}{c|}{Novel-View Synthesis}
        & \multicolumn{3}{c}{Degradation Estimation} \\
        \cmidrule(lr){3-5}\cmidrule(lr){6-8}
        & & PSNR $\uparrow$ & SSIM $\uparrow$ & SAM $\downarrow$
        & MTE $\downarrow$ & MRE $\downarrow$ & DAE $\downarrow$ \\
        \midrule
        \multirow{3}{*}{None}
        & CASSI-Global & \textbf{30.98} & \textbf{0.923} & \textbf{6.19} & -- & -- & -- \\
        & SGDE~\cite{he2026sgde} + GS & 28.68 & \underline{0.907} & 6.53 & \textbf{0.003} & \textbf{0.001} & \textbf{0.003} \\
        & Ours & \underline{30.93} & \textbf{0.923} & \underline{6.20} & \underline{0.040} & \underline{0.011} & \underline{0.031} \\
        \midrule
        \multirow{3}{*}{Small}
        & CASSI-Global & 21.20 & 0.750 & 11.37 & -- & -- & -- \\
        & SGDE~\cite{he2026sgde} + GS & \underline{27.49} & \underline{0.889} & \underline{7.26} & \underline{0.091} & \underline{0.029} & \underline{0.034} \\
        & Ours & \textbf{30.43} & \textbf{0.916} & \textbf{6.46} & \textbf{0.027} & \textbf{0.008} & \textbf{0.017} \\
        \midrule
        \multirow{3}{*}{Large}
        & CASSI-Global & 16.57 & 0.595 & 20.58 & -- & -- & -- \\
        & SGDE~\cite{he2026sgde} + GS & \underline{19.06} & \underline{0.698} & \underline{7.23} & \underline{3.274} & \underline{2.258} & \underline{1.752} \\
        & Ours & \textbf{29.67} & \textbf{0.906} & \textbf{6.71} & \textbf{0.191} & \textbf{0.187} & \textbf{0.020} \\
        \bottomrule
    \end{tabular}}
\end{table}

To evaluate robustness to frame-wise geometric perturbations, we consider three perturbation levels under the standard 28-band configuration: None, Small, and Large. None uses the nominal imaging operator, while small perturbations limit each mask-translation component to $\pm$1 pixel and both angular offsets to $\pm$1$^\circ$. Large perturbations extend these limits to $\pm$5 pixels and $\pm$5$^\circ$. For comparison, we adopt a two-stage pipeline (SGDE+GS) that first applies SGDE~\cite{he2026sgde} to independently reconstruct HSIs and estimate degradation for each view, followed by training the same Gaussian backbone. We extend SGDE to estimate dispersion direction and use its single-kernel variant, as multi-kernel optimization takes several times longer. Nevertheless, SGDE+GS requires a reference mask and several hours of HSI reconstruction per scene before Gaussian training.

\begin{figure}[!t]
	\centering
	\includegraphics[width=1.0\linewidth]{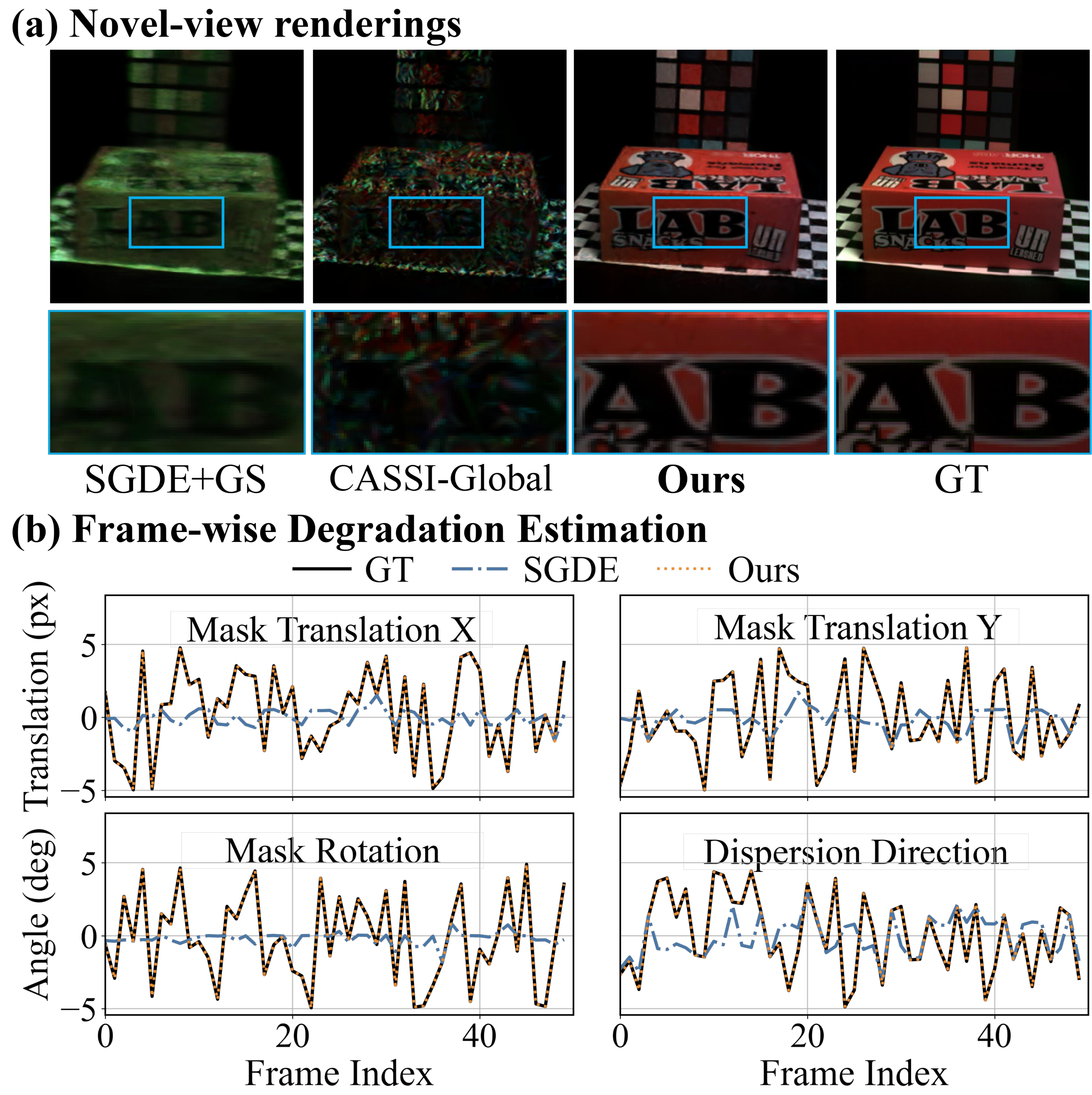}
	\caption{ Qualitative comparison under large perturbation. (a) Novel-view renderings. (b) Frame-wise degradation parameters estimated by SGDE~\cite{he2026sgde} and our method. The plots show the first 50 training frames.}
	\label{fig:degradation}
\end{figure}

As shown in \cref{tab:degradation_estimation}, CASSI-Global suffers a sharp PSNR drop from 30.98 to 16.57 dB as perturbations increase. SGDE+GS maintains reasonable performance under small perturbations, but deteriorates substantially under large perturbations. In contrast, DAH-GS exhibits only a 1.26 dB decrease under large perturbations, while achieving MTE, MRE, and DAE of 0.191 pixels, 0.187$^\circ$, and 0.020$^\circ$, respectively. Even when independent single-frame degradation estimation becomes unreliable, joint multi-view optimization can still recover the scene, highlighting the potential of multi-view CASSI acquisition. \Cref{fig:degradation} shows that the frame-wise parameters estimated by DAH-GS closely match the GT values. These results, together with the mask recovery results in \cref{fig:s3}, demonstrate that DAH-GS accurately estimates global and frame-wise degradation parameters.

\subsection{Real-World Experiments}
\label{sec:real_experiments}

\begin{figure*}[!t]
	\centering
	\includegraphics[width=1.0\linewidth]{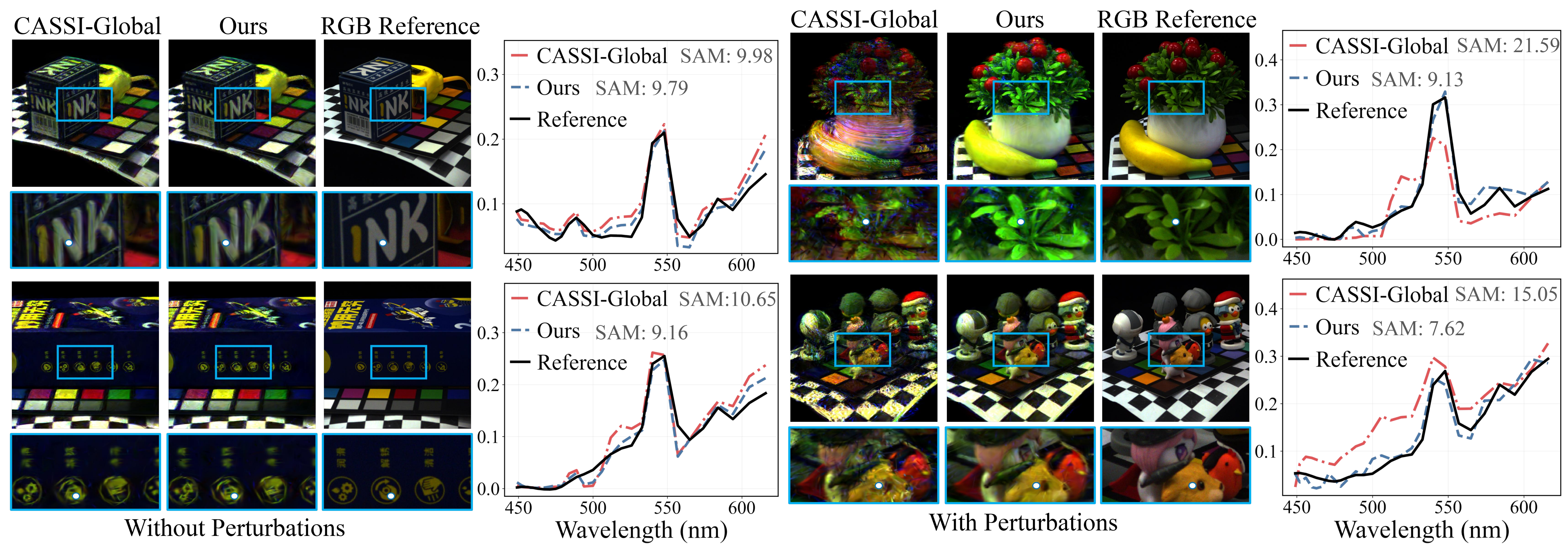}
	\caption{HNVS and recovered spectra from real CASSI measurements without (left) and with (right) geometric perturbations.}
	\label{fig:realdata}
\end{figure*}

We further evaluate DAH-GS on real measurements. As shown in \cref{fig:R1}, DAH-GS enables HNVS from real CASSI measurements, with recovered spectra closely matching spectrometer references. \Cref{fig:realdata} compares DAH-GS and CASSI-Global under different acquisition conditions. Both methods achieve comparable results without deliberate perturbations. However, under geometric perturbations, DAH-GS better preserves spatial details and spectral fidelity, reducing SAM from 21.59$^\circ$ to 9.13$^\circ$ and from 15.05$^\circ$ to 7.62$^\circ$ at the two evaluated locations, demonstrating the effectiveness of frame-wise degradation estimation in real systems.

\begin{figure}[!t]
	\centering
	\includegraphics[width=1.0\linewidth]{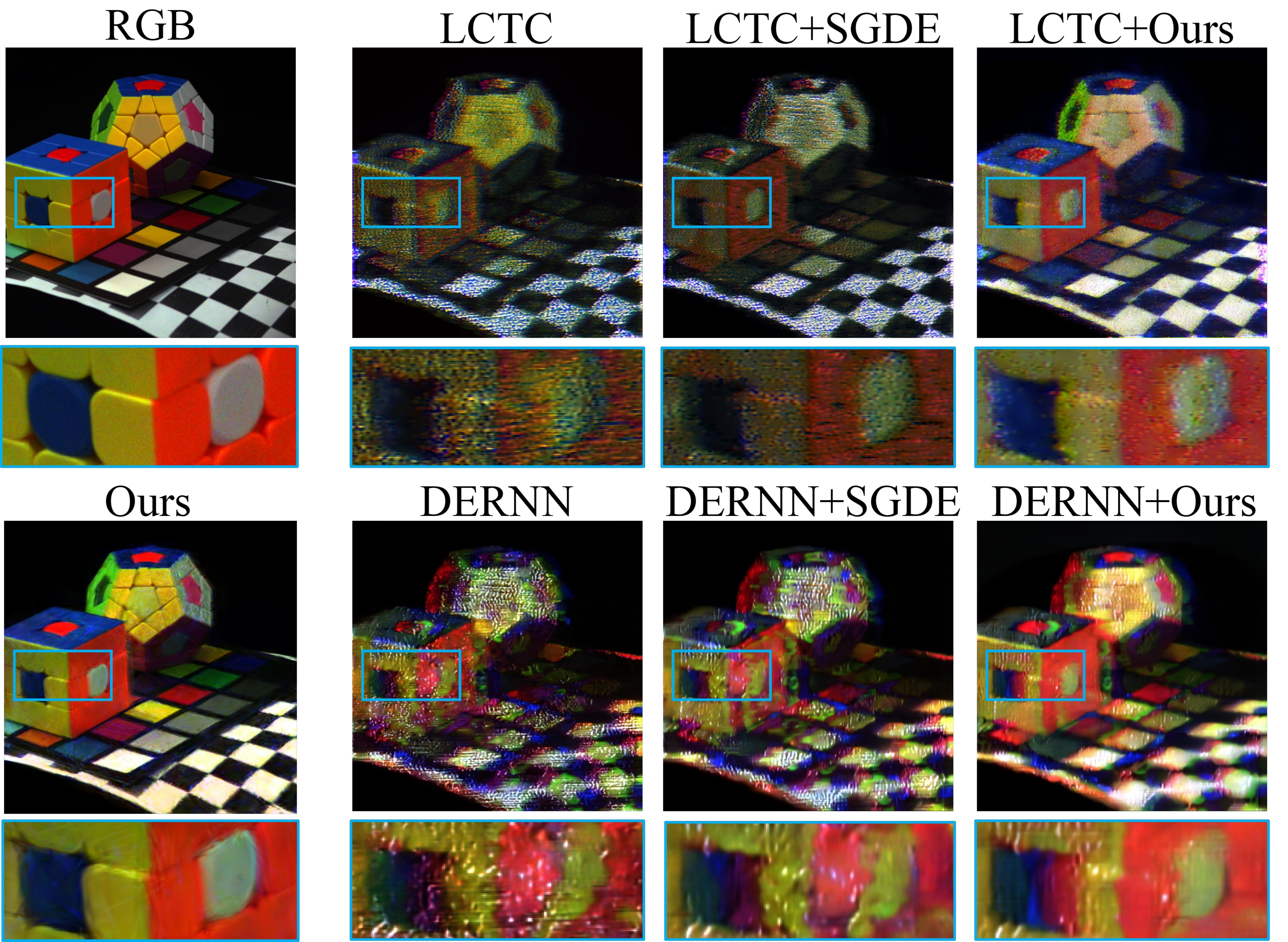}
	\caption{Qualitative comparison of HSI reconstruction on real CASSI measurements. LCTC~\cite{chen2025lctc} and DERNN~\cite{dong2024degradation} are evaluated using imaging parameters estimated by SGDE~\cite{he2026sgde} and Ours.}
	\label{fig:transf}
\end{figure}

To further evaluate the utility of the estimated imaging parameters, we apply them to two existing CASSI reconstruction methods, self-supervised LCTC~\cite{chen2025lctc} and supervised DERNN~\cite{dong2024degradation}. As shown in \cref{fig:transf}, both methods exhibit noticeable artifacts when using reference imaging parameters. SGDE-estimated parameters~\cite{he2026sgde} provide limited improvements, whereas DAH-GS estimates yield better visual quality, particularly for LCTC. These results demonstrate that the estimated imaging parameters are not specific to DAH-GS and can be reused by other CASSI reconstruction methods. Furthermore, imaging parameters estimated from other scenes can still improve reconstruction quality, but with some degradation compared to same-scene estimation. Additional results are provided in Supplementary \cref{sec:Cross_Scene}.

\subsection{Ablation Experiments}
\label{sec:ablation}

\begin{figure}[!t]
	\centering
	\includegraphics[width=1.0\linewidth]{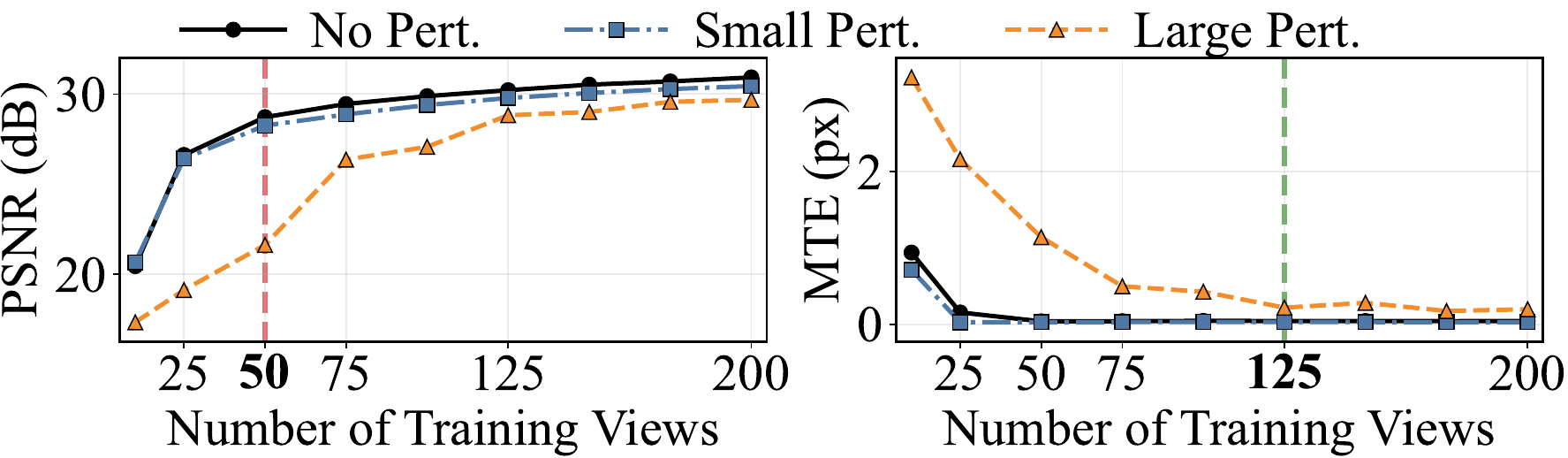}
	\caption{Effect of the number of training views on HNVS quality and degradation estimation under different perturbation levels.}
	\label{fig:view_number}
\end{figure}

\paragraph{Number of Training Views.}
We investigate the effect of the number of training views.
As shown in \cref{fig:view_number}, increasing the number of views improves HNVS quality and degradation estimation accuracy, with diminishing returns at higher view counts. Performance approaches saturation with around 50 views under no or small perturbations, whereas approximately 125 views are required under large perturbations.

\paragraph{HSI-Supervised NVS.} We compare our Gaussian backbone with existing spectral NVS methods~\cite{perez2025unmix,li2024spectralnerf,lincetto2025multimodalstudio,meyer2025multi} under direct HSI supervision. As shown in \cref{tab:hsi_nvs_comparison}, our Gaussian backbone achieves the best PSNR (32.48 dB), the lowest SAM (4.35$^\circ$), the shortest training time, and the highest rendering speed among the compared methods.

\begin{figure}[!t]
	\centering
	\includegraphics[width=1.0\linewidth]{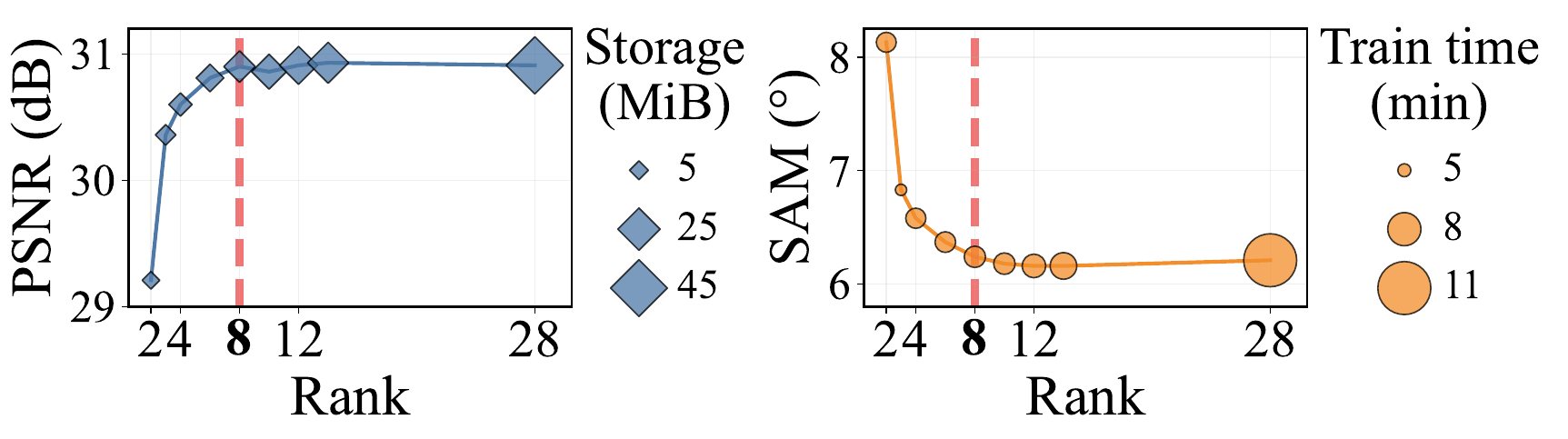}
	\caption{Ablation study on spectral rank. Bubble sizes indicate storage (left) and training time (right).}
	\label{fig:rank}
\end{figure}

\paragraph{Spectral Rank.}
We investigate the effect of spectral rank (K), as illustrated in \cref{fig:rank}.  Increasing the rank initially improves reconstruction quality, while improvements in PSNR and SAM diminish beyond \(K=8\). Meanwhile, storage requirements and training time continue to increase with the rank. We therefore select \(K=8\) to balance reconstruction accuracy and computational efficiency.

\begin{table}[!t]
    \centering
    \caption{Comparison of HSI-supervised NVS methods.}
    \label{tab:hsi_nvs_comparison}
    \setlength{\tabcolsep}{1 pt}
    \renewcommand{\arraystretch}{0.9}
    \resizebox{\columnwidth}{!}{%
    \begin{tabular}{c|ccccc}
        \toprule
        Method & PSNR $\uparrow$ & SSIM $\uparrow$ & SAM $\downarrow$ & Train Time $\downarrow$ & FPS $\uparrow$ \\
        \midrule
        UnMix-NeRF~\cite{perez2025unmix} & 26.84 & 0.862 & 6.98 & 58.23 min & 0.68 \\
        SpectralNeRF~\cite{li2024spectralnerf} & 31.82 & 0.946 & \underline{4.70} & 502.86 min & 0.28 \\
        MultimodalStudio~\cite{lincetto2025multimodalstudio} & 29.90 & 0.937 & 4.80 & 63.65 min & 0.67 \\
        MS-Splatting~\cite{meyer2025multi} & \underline{31.88} & \textbf{0.968} & 4.86 & \underline{13.13 min} & \underline{234} \\
        Ours (HSI + GS) & \textbf{32.48} & \underline{0.965} & \textbf{4.35} & \textbf{12.03 min} & \textbf{241} \\
        \bottomrule
    \end{tabular}}
\end{table}

\section{Conclusion}
\label{sec:conclusion}
We presented DAH-GS, an end-to-end framework that reconstructs a hyperspectral 3D Gaussian representation from multi-view CASSI measurements while jointly estimating global imaging parameters and frame-wise geometric corrections. DAH-GS exploits cross-view consistency to constrain ill-posed spectral recovery and degradation estimation. Experiments demonstrate that DAH-GS achieves high-quality HNVS and remains robust to geometric perturbations, highlighting the potential of multi-view CASSI acquisition. Furthermore, the estimated imaging parameters can be plugged into existing CASSI reconstruction methods to improve reconstruction quality. DAH-GS currently relies on RGB-assisted camera poses. Future work will explore camera pose estimation directly from CASSI measurements.

\section{LLM Usage Statement}
ChatGPT (OpenAI) was used to assist with English writing and language refinement. Codex (OpenAI) assisted with code implementation, with all generated code reviewed and tested by the authors. All scientific contributions, experimental results, and conclusions were developed and verified by the authors.

{\small
\bibliographystyle{ieeenat_fullname}
\bibliography{main}
}

\clearpage
\setcounter{page}{1}
\maketitlesupplementary

\appendix

\begin{figure}[t]
	\centering
	\includegraphics[width=\linewidth]{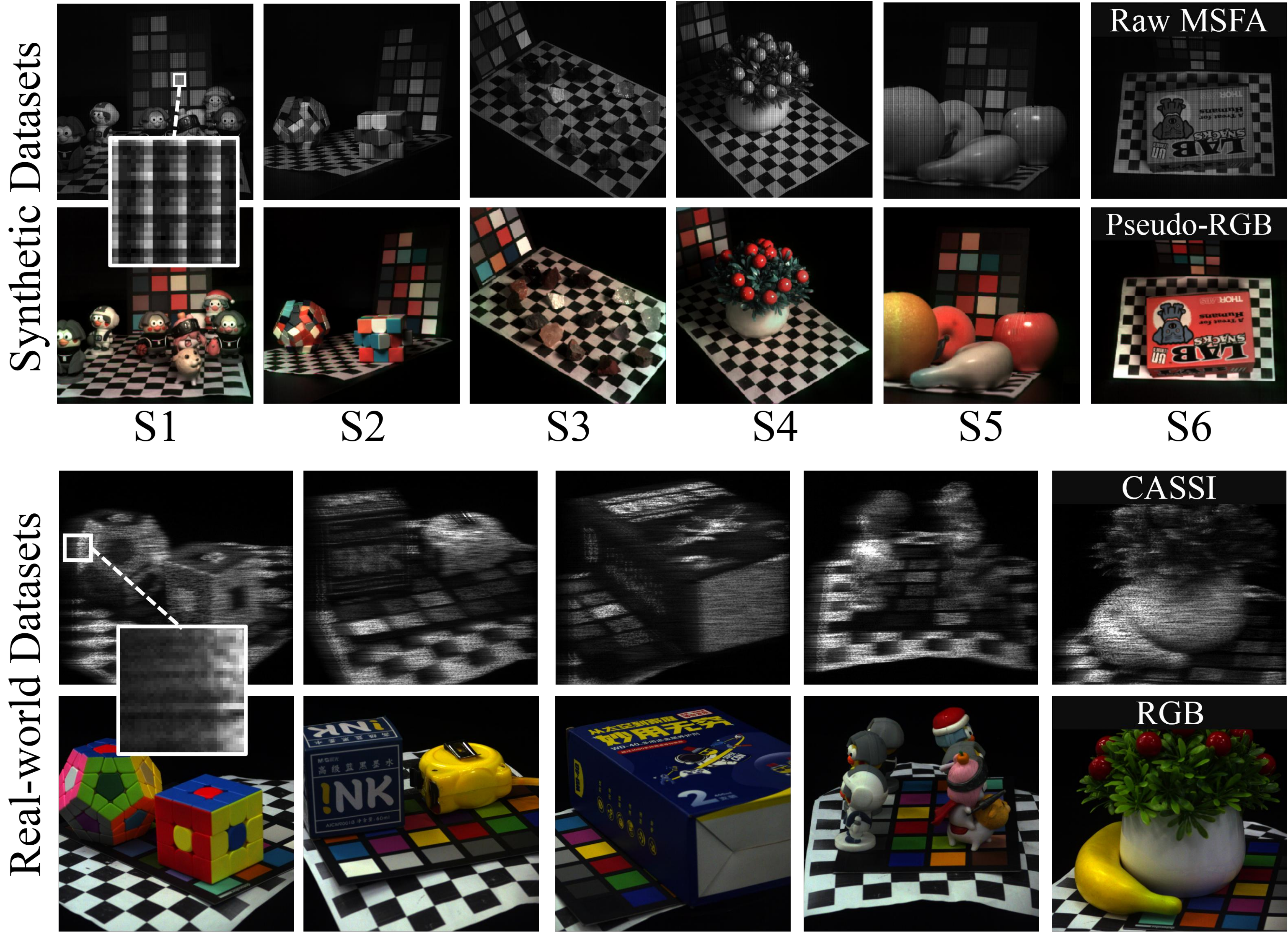}
	\caption{Overview of the synthetic (S1--S6) and real-world (R1--R5) datasets. The synthetic scenes show raw MSFA images and their pseudo-RGB, while the real-world scenes show CASSI measurements and simultaneously captured RGB images.}
	\label{fig:dataset}
\end{figure}

This supplementary material provides additional details on dataset construction (\cref{sec:supp_dataset}), identifiability analysis (\cref{sec:supp_identifiability}),
implementation details (\cref{sec:supp_implementation}), and experimental results  (\cref{sec:supp_results}).

\section{Dataset Construction and Acquisition}
\label{sec:supp_dataset}

\subsection{Synthetic Dataset Construction}
\label{sec:supp_synthetic_dataset}
\paragraph{MSFA Acquisition and Preprocessing.}
Conventional hyperspectral cameras often rely on spatial or spectral scanning, which can introduce geometric distortions or inter-band misregistration during multi-view acquisition. To avoid these issues, we employ a snapshot $4\times4$ multispectral filter array (MSFA) camera that captures 16 spectral channels in a single exposure.

\begin{figure}[t]
	\centering
	\includegraphics[width=\linewidth]{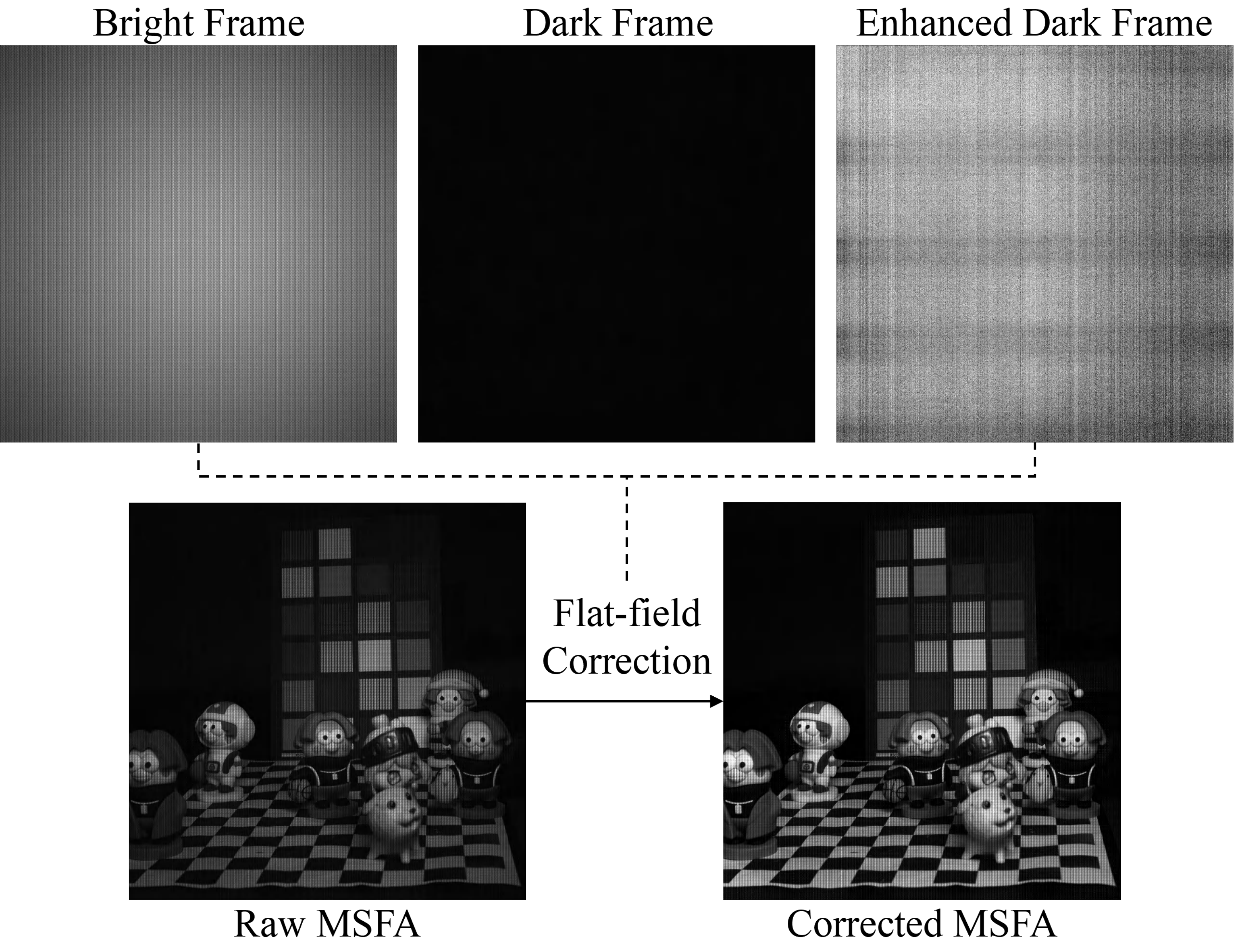}
	\caption{Flat-field correction of MSFA images. The top row shows the bright and dark reference frames, along with a contrast-enhanced dark frame for visualization only. The bottom row compares the raw and corrected MSFA images.}
	\label{fig:Flat_field_correction}
\end{figure}

\begin{figure*}[t]
    \centering
    \includegraphics[width=0.98\textwidth]{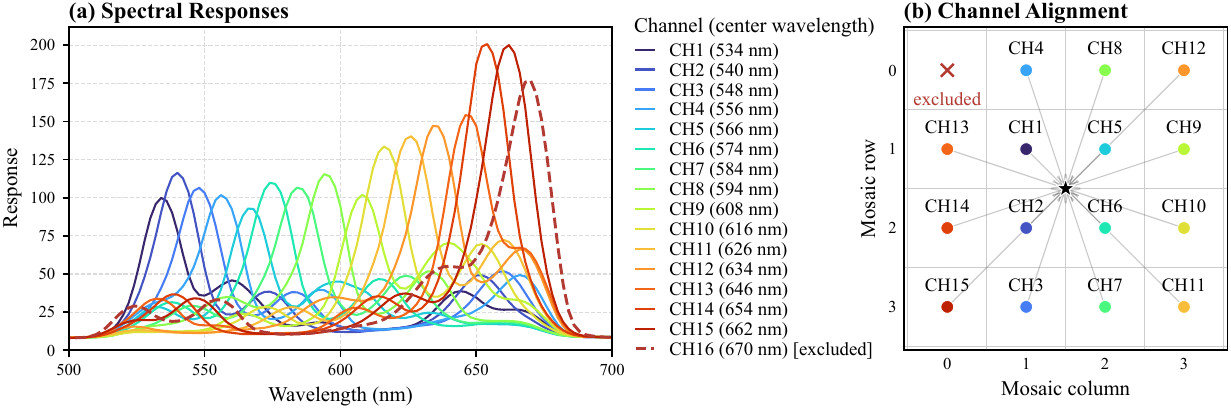}
    \caption{MSFA characterization.
    	(a) Spectral responses of the 16 channels, with CH16 excluded due to image blur.
    	(b) Channel alignment showing the spatial offsets of the remaining 15 channels relative to the common center of the $4\times4$ mosaic cell.}
    \label{fig:supp_msfa}
\end{figure*}

We first apply dark-frame subtraction to remove sensor offsets, followed by flat-field correction to compensate for spatial illumination variations, as shown in \cref{fig:Flat_field_correction}. Unlike conventional pixel-wise correction, we estimate a shared flat-field factor for each $4\times4$ MSFA mosaic cell to preserve the relative spectral responses of its filters. Since each filter covers a $2\times2$ block of sensor pixels, these pixels are averaged to obtain one mosaic sample. To compensate for differences in spectral sensitivity across channels, we further apply a filter-specific gain:
\begin{equation}
	g_c=\frac{\max_k p_k}{p_c},
	\qquad p_c=\max_\lambda r_c(\lambda),
	\label{eq:supp_channel_gain}
\end{equation}
where $r_c(\lambda)$ denotes the measured spectral response of channel $c$. The resulting mosaic is separated into spectral channels, which are then spatially aligned to a common sampling center to compensate for the positional offsets of the filters, as illustrated in \cref{fig:supp_msfa}. CH16 (670~nm) is excluded due to image blur, leaving 15 valid channels spanning 534--662~nm.

\begin{figure}[t]
    \centering
    \includegraphics[width=\linewidth]{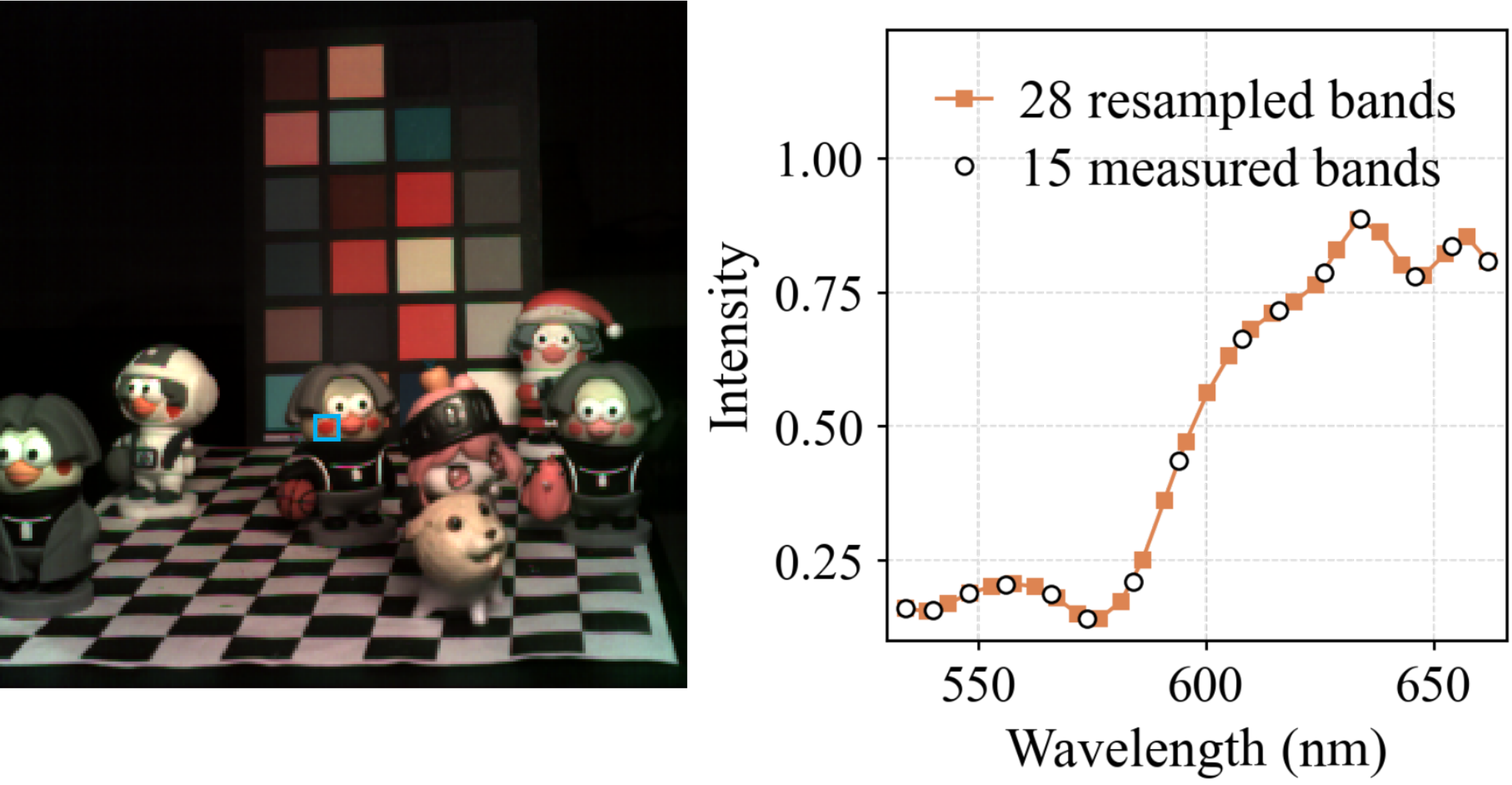}
    \caption{Spectral resampling example from S1. The 28-band samples are
    obtained from the same cubic curve defined by the 15 measured MSFA bands.}
    \label{fig:supp_interpolation}
\end{figure}

\paragraph{Spectral Resampling.}
To match the spectral dimensionalities used by existing CASSI reconstruction methods~\cite{chen2025lctc, zhang2024dual, huang2026lrdun, he2026sgde}, we resample the 15 measured channels onto uniform wavelength grids using cubic interpolation. We evaluate three spectral configurations: the original 15 bands, 28 resampled bands, and 26+2 bands formed by adding two zero-valued boundary bands to the 26-band spectra. As shown in \cref{fig:supp_interpolation}, interpolation provides denser spectral sampling without introducing additional spectral information.

\subsection{Real-World CASSI System and Calibration}
\label{sec:supp_real_system}

\begin{figure}[t]
	\centering
	\includegraphics[width=\linewidth]{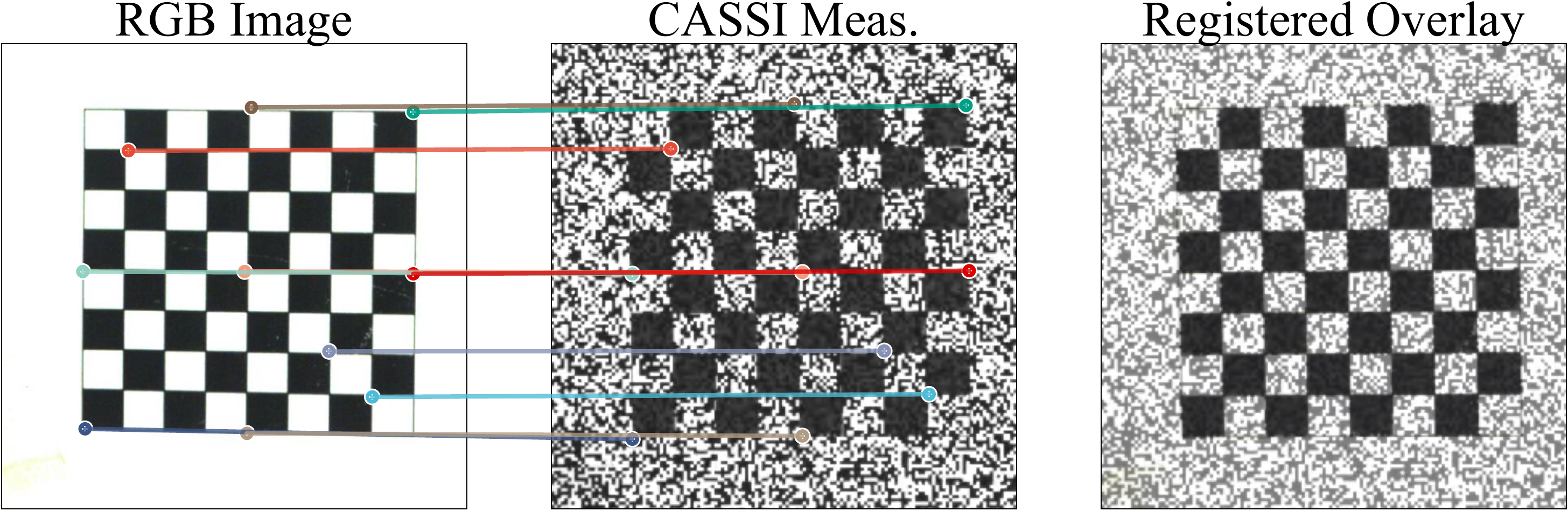}
	\caption{RGB–CASSI camera registration. Colored lines indicate corresponding points between the RGB image and CASSI measurement. The registered overlay shows the alignment after registration.}
	\label{fig:camera_registration_points}
\end{figure}

\begin{figure}[t]
	\centering
	\includegraphics[width=\linewidth]{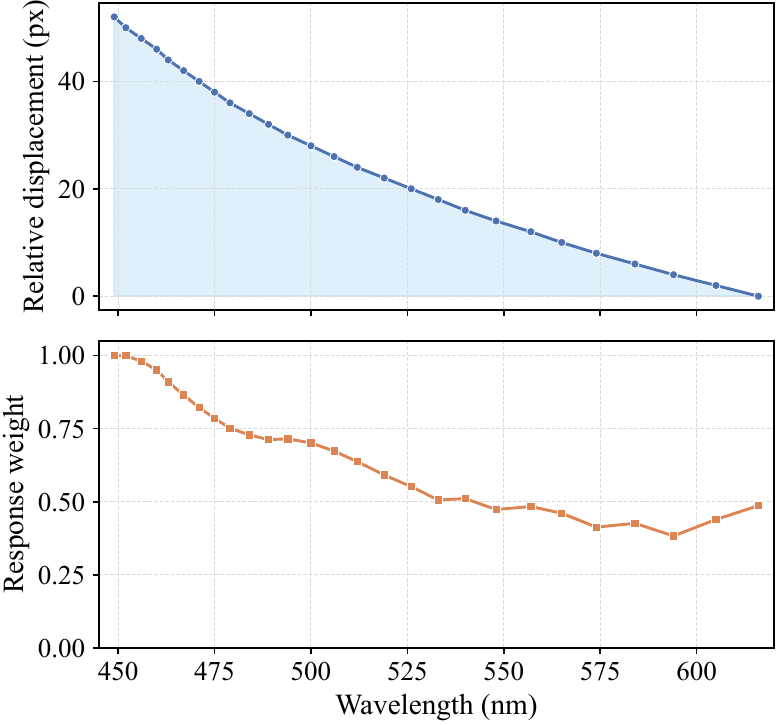}
	\caption{Spectral calibration of the CASSI system. The top plot shows the wavelength-dependent spatial displacement relative to the longest wavelength, while the bottom plot shows the normalized spectral response weights.}
	\label{fig:supp_cassi_calibration}
\end{figure}

Our system employs a beam splitter to simultaneously capture CASSI measurements and RGB reference images, as shown in \cref{fig:system}. Since the coded aperture blocks approximately 50\% of the incident light, we use a reducing 4F relay with a magnification of 0.5 to increase the irradiance at the CASSI detector, enabling both cameras to operate under the same exposure time.

The beam splitter provides nearly coincident viewpoints for the two cameras, allowing their images to be aligned using a 2D similarity transform estimated from calibration correspondences. As shown in \cref{fig:camera_registration_points}, we map the RGB reference images to the CASSI coordinate system while keeping the CASSI measurements unchanged. This preserves the pixel-wise correspondence between the coded aperture and detector measurements required by the forward imaging model. Similar to the MSFA preprocessing, we apply dark-frame subtraction and global intensity normalization.

For spectral calibration, we use a monochromator to measure the relationship between wavelength and spatial displacement on the CASSI detector. Although the forward model uses a fixed inter-band displacement of $s=2$ pixels, the corresponding wavelengths are not uniformly spaced due to nonlinear spectral dispersion. We use the measured dispersion curve to determine the wavelengths of 27 spectral bands spanning 449--616~nm. We also estimate relative spectral response correction factors from color-chart measurements. These factors are applied to the rendered HSIs after reconstruction by scaling each spectral band. The resulting calibrations are shown in \cref{fig:supp_cassi_calibration}.

\section{Identifiability Analysis}
\label{sec:supp_identifiability}

We analyze the identifiability of the scene and imaging parameters jointly estimated in DAH-GS. Specifically, we examine inherent ambiguities, blind mask recovery, geometric sensitivity, and the role of multi-view constraints in limiting scene compensation. Rather than establishing global uniqueness, our analysis aims to clarify the underlying mechanisms and limitations of joint estimation.

Following \cref{eq:spectral_expansion}--\cref{eq:cassi_prediction} in the main paper, the predicted measurement can be written as
\begin{equation}
	\begin{aligned}
		\hat{\mathbf{Y}}_v(\mathbf u)
		&=\sum_{c=0}^{C-1}
		\hat{\mathbf{X}}_{v,c}(\mathbf p_{v,c})
		\mathbf{M}\!\left(\mathbf{R}(\rho_v)^\top
		(\mathbf p_{v,c}-\mathbf t_v)\right),\\
		\mathbf p_{v,c}
		&=\mathbf u-
		(sc,sc\tan\theta_v)^\top,\\
		\theta_v&=\theta_{\mathrm{ref}}+\Delta\theta_v,
	\end{aligned}
	\label{eq:ident_forward}
\end{equation}
where $\hat{\mathbf{Y}}_v(\mathbf u)$ denotes the predicted measurement at detector coordinate $\mathbf u$ in view $v$, and $\hat{\mathbf{X}}_{v,c}$ is the $c$-th spectral band rendered from the shared 3D Gaussian representation. Here, $\mathbf M$ is the unknown effective mask, $s$ is the dispersion step per spectral band, and $\mathbf t_v$ and $\rho_v$ denote the frame-wise mask translation and rotation, respectively. The dispersion angle $\theta_v$ consists of a shared reference angle $\theta_{\mathrm{ref}}$ and a frame-wise deviation $\Delta\theta_v$.

\subsection{Inherent Ambiguities and Gauge Fixing}
\label{sec:Inherent_Ambiguities}
Jointly estimating the mask, scene representation, and geometric parameters introduces several inherent ambiguities.

First, the effective mask and scene radiance exhibit a scale ambiguity:
\begin{equation}
	\mathbf{M}'=a\mathbf{M},\qquad
	\hat{\mathbf{X}}'_{v,c}=a^{-1}\hat{\mathbf{X}}_{v,c},
	\qquad a>0.
	\label{eq:ident_scale}
\end{equation}
This transformation leaves all predicted measurements unchanged. Thus, their absolute intensity scales cannot be separately recovered without additional photometric information.

Second, the shared mask and frame-wise geometric corrections contain a reference-coordinate ambiguity. Let $\mathcal{T}_v$ denote the rigid transformation specified by $(\rho_v,\mathbf t_v)$, such that $\mathbf{M}_v=\mathbf{M}\circ \mathcal{T}_v^{-1}$. For any common rigid transformation $H$, define
\begin{equation}
	\mathbf{M}'=\mathbf{M}\circ H^{-1},
	\qquad \mathcal{T}'_v=\mathcal{T}_vH^{-1}.
	\label{eq:ident_mask_gauge}
\end{equation}
It follows that
\begin{equation}
	\mathbf{M}'\circ(\mathcal{T}'_v)^{-1}
	=\mathbf{M}\circ \mathcal{T}_v^{-1}=\mathbf{M}_v.
\end{equation}
Therefore, common mask translations and rotations can be absorbed into the shared mask without changing the effective mask of any viewpoint.

Likewise, the dispersion-angle decomposition admits
\begin{equation}
	\theta'_{\mathrm{ref}}
	=\theta_{\mathrm{ref}}+b,\qquad
	\Delta\theta'_v=\Delta\theta_v-b,
	\label{eq:ident_angle_gauge}
\end{equation}
which preserves every $\theta_v$.

These ambiguities motivate the recentering strategy and intensity alignment in DAH-GS. Recentering selects a consistent geometric reference, while intensity alignment accounts for the global photometric scale ambiguity during evaluation. Their implementation details are provided in \cref{sec:supp_implementation}.

\subsection{Blind Mask Recovery and Geometric Parameter Sensitivity}

\noindent\textbf{Blind mask recovery.}
We first consider a simplified imaging model without spectral dispersion, assuming view-independent radiance and known surface correspondences. Each observation is expressed as
\begin{equation}
	y_{v,i}=m_i r_{j(v,i)},
	\label{eq:ident_blind}
\end{equation}
where $m_i$ is the transmittance of a mask pixel and $r_{j(v,i)}$ denotes the radiance of the surface point observed through that pixel.

If the same surface point $j$ is observed through two mask pixels $i$ and $k$ in different views, their measurement ratio gives
\begin{equation}
	\frac{y_{v,i}}{y_{v',k}}
	=\frac{m_i r_j}{m_k r_j}
	=\frac{m_i}{m_k}.
	\label{eq:ident_relative_mask}
\end{equation}
Thus, the relative mask transmittance can be determined without knowing the surface radiance.

For positive observations, taking logarithms of \cref{eq:ident_blind} gives
\begin{equation}
	\log y_{v,i}=\log m_i+\log r_{j(v,i)}.
\end{equation}
To preserve the measurements, changes to the mask and scene radiance must satisfy
\begin{equation}
	\delta\log m_i+
	\delta\log r_j=0,
	\qquad (i,j)\in\mathcal E,
	\label{eq:ident_graph}
\end{equation}
where $\mathcal E$ denotes the set of observed correspondences between mask pixels and 3D surface points.

These correspondences form a bipartite graph connecting mask pixels and surface points. If the same surface point is observed through different mask pixels, \cref{eq:ident_graph} requires their log-transmittance changes to be equal. When the graph is connected, this constraint extends to all observed nodes, giving
\begin{equation}
	\delta\log m_i=\gamma,\qquad
	\delta\log r_j=-\gamma,
	\quad \forall i,j,
	\label{eq:ident_graph_result}
\end{equation}
where $i$ and $j$ index the observed mask pixels and surface points, respectively. Therefore, mask--scene compensation is restricted to a single global scaling factor. Otherwise, each connected component may retain an independent scale ambiguity.

This result illustrates how multi-view observations constrain blind mask recovery. In contrast, independently reconstructed views can adjust their scene radiances separately, leaving greater freedom for mask--scene compensation.

The complete CASSI model additionally involves spectral mixing, occlusion, and view-dependent appearance. Therefore, graph connectivity alone does not guarantee blind mask recovery. Nevertheless, this simplified analysis  provides a theoretical motivation for blind mask estimation in DAH-GS.

\noindent\textbf{Geometric parameter sensitivity.}
Let
$\mathbf q_{v,c}
=\mathbf{R}(\rho_v)^\top(\mathbf p_{v,c}-\mathbf t_v)$
and
$\mathbf{J}_{\mathrm{rot}}=\left[\begin{smallmatrix}0&-1\\1&0\end{smallmatrix}\right]$.
For small mask translations and rotations, first-order expansion of Eq.~\eqref{eq:ident_forward} gives
\begin{equation}
	\begin{aligned}
		\delta\hat{\mathbf{Y}}_v(\mathbf u)
		\simeq-\sum_c&
		\hat{\mathbf{X}}_{v,c}(\mathbf p_{v,c})
		\nabla \mathbf{M}(\mathbf q_{v,c})^\top\\
		&\cdot\left[
		\mathbf{R}(\rho_v)^\top\delta\mathbf t_v
		+\mathbf{J}_{\mathrm{rot}}\mathbf q_{v,c}\delta\rho_v
		\right].
	\end{aligned}
	\label{eq:ident_mask_gradient}
\end{equation}
Hence, geometric perturbations induce measurement variations governed by the spatial gradients of the mask. Similarly, differentiation with respect to the dispersion angle yields
\begin{equation}
	\frac{\partial\hat{\mathbf{Y}}_v}{\partial\theta_v}
	=-s\sec^2\theta_v
	\sum_{c=0}^{C-1}
	c\,\partial_y
	\left(\hat{\mathbf{X}}_{v,c}\odot\mathbf{M}_v\right)
	(\mathbf p_{v,c}).
	\label{eq:ident_angle_gradient}
\end{equation}
Here, $\partial_y$ denotes differentiation with respect to the second spatial coordinate. The factor $c$ reflects the band-dependent displacement, while the spatial derivative includes the gradients of both the scene and the mask.

Because the coded mask contains dense, sharp transitions, geometric perturbations produce high-frequency measurement variations that are difficult to compensate for through the relatively smooth scene representation. This makes geometric errors easier to identify and estimate.

However, certain geometric errors can still be compensated by changes in the scene or mask. In particular, mask translations along the dispersion axis can be coupled with spectral re-indexing, as discussed below.

\subsection{Multi-view Constraints on Ambiguities}

DAH-GS constrains such compensation by representing all viewpoints through a shared 3D Gaussian model. We first analyze how this shared representation limits scene compensation, followed by an example of mask translations.

\noindent\textbf{Proposition 1 (Restricted scene compensation freedom).}
Consider two reconstruction models under the same imaging parameters: one independently optimizes the HSI of each view, while the other renders all HSIs from a shared 3D representation $\mathbf g$. Let $\mathbf x_v=\operatorname{vec}(\hat{\mathbf X}_v)$ denote the vectorized HSI for view $v$. For the same scene and imaging parameters, any first-order measurement variation produced by the shared 3D representation can also be produced by independently varying the HSIs.

\noindent\textit{Proof.}
Let $\boldsymbol\eta$ denote the mask and geometric parameters.
For independently variable HSIs, the first-order variation
of the predicted measurements is
\begin{equation}
	\delta\hat{\mathbf y}
	=J_\eta\delta\boldsymbol\eta
	+J_{\mathrm{ind}}\delta\mathbf x,
	\label{eq:ident_independent}
\end{equation}
where $\hat{\mathbf y}$ stacks the predicted measurements
of all viewpoints, and $\mathbf x$ stacks their vectorized HSIs.
The Jacobians with respect to the imaging parameters and
HSIs are defined as
\begin{equation}
	J_\eta=\frac{\partial\hat{\mathbf y}}
	{\partial\boldsymbol\eta},
	\qquad
	J_{\mathrm{ind}}=\frac{\partial\hat{\mathbf y}}
	{\partial\mathbf x},
\end{equation}
respectively. Here, $J_{\mathrm{ind}}$ is block-diagonal,
since each predicted measurement depends only on the
corresponding HSI when the imaging parameters are fixed.

For the shared 3D representation, all viewpoint HSIs are rendered from the same parameters $\mathbf g$. Their first-order variation is
\begin{equation}
	\delta\mathbf x=D\delta\mathbf g,
	\qquad
	D=\frac{\partial\mathbf x}{\partial\mathbf g}.
\end{equation}
Substituting this into \cref{eq:ident_independent} gives
\begin{equation}
	\delta\hat{\mathbf y}
	=J_\eta\delta\boldsymbol\eta
	+J_{\mathrm{ind}}D\delta\mathbf g.
\end{equation}
By the chain rule, the scene Jacobian for the shared representation is
\begin{equation}
	J_g=J_{\mathrm{ind}}D,
\end{equation}
This means that any measurement variation produced by
adjusting the shared 3D representation can also be
produced by independently adjusting the HSIs. Therefore,
\begin{equation}
	\operatorname{col}(J_g)
	\subseteq
	\operatorname{col}(J_{\mathrm{ind}}).
	\label{eq:ident_subspace}
\end{equation}
Now consider a fixed imaging-parameter perturbation
$\delta\boldsymbol\eta$. Both models can adjust the scene
to compensate for the resulting measurement variation
$J_\eta\delta\boldsymbol\eta$. Since independent HSIs
allow a larger set of scene variations, the minimum
residual satisfies
\begin{equation}
	\boxed{
		\begin{aligned}
			&\min_{\delta\mathbf g}
			\|J_g\delta\mathbf g+
			J_\eta\delta\boldsymbol\eta\|_2^2\\
			&\quad\geq
			\min_{\delta\mathbf x}
			\|J_{\mathrm{ind}}\delta\mathbf x+
			J_\eta\delta\boldsymbol\eta\|_2^2.
	\end{aligned}}
	\label{eq:ident_residual}
\end{equation}
Thus, the shared 3D representation cannot provide greater freedom to compensate for imaging-parameter errors than independently optimized HSIs. The inequality is strict when some imaging-parameter errors can be better compensated by independent HSIs than by the shared representation.
\hfill$\square$

\noindent\textbf{Example: Spectral Compensation for Mask Translations.}
To illustrate this effect, consider mask translations along the dispersion axis. For simplicity, we assume horizontal dispersion ($\theta_v=0$) and no mask rotation ($\rho_v=0$). Let the mask translation be $t_v^x=sm_v$, where $m_v\in\mathbb{Z}$. The predicted measurement is then
\begin{equation}
	\hat{\mathbf{Y}}_v^{(m_v)}(\mathbf u)
	\!=\!\sum_c \mathbf{M}(\mathbf u\!-\!s(c+m_v)\mathbf e_x)
	\hat{\mathbf{X}}_{v,c}(\mathbf u-sc\mathbf e_x).
	\label{eq:ident_shift}
\end{equation}
By substituting $k=c+m_v$, the interior spectral bands can be equivalently expressed using the unshifted mask and a re-indexed HSI:
\begin{equation}
	\widetilde{\mathbf{X}}_{v,k}(\mathbf q)
	=\hat{\mathbf{X}}_{v,k-m_v}(\mathbf q+sm_v\mathbf e_x).
	\label{eq:ident_reindex}
\end{equation}
The remaining discrepancy arises from spectral and spatial boundary effects. For a single view, mask translation can therefore be approximately compensated by a spectral shift. However, such compensation may be inconsistent across views, which cannot be simultaneously explained by a single shared spectrum.

Consider two views $A$ and $B$ observing the same surface point $P$. We assume that each surface point has the same spectrum across views and that local spatial variations in scene radiance are negligible. Let $S_P(c)$ denote the spectrum of point $P$, and $\widetilde S_{P,v}(c)$ denote the spectrum required to compensate for the mask displacement $\epsilon_v=sm_v$ in view $v$. Assuming locally smooth spectra, the spectral compensation can be approximated as
\begin{equation}
	\begin{aligned}
		\widetilde S_{P,v}(c)
		&\approx S_P\left(c-\frac{\epsilon_v}{s}\right)\\
		&\simeq S_P(c)
		-\frac{\epsilon_v}{s}
		\frac{\partial S_P(c)}{\partial c}.
	\end{aligned}
	\label{eq:ident_spectral_shift}
\end{equation}

If a single shared spectrum must explain both views, the minimum squared spectral inconsistency is
\begin{equation}
	\begin{aligned}
		\mathcal L_{\mathrm{inc}}^*
		&=\min_{S}
		\sum_{v\in\{A,B\}}
		\|\widetilde S_{P,v}-S\|_2^2\\
		&=\frac12
		\|\widetilde S_{P,A}-\widetilde S_{P,B}\|_2^2\\
		&\approx
		\boxed{
			\frac{(\epsilon_A-\epsilon_B)^2}{2s^2}
			\left\|
			\frac{\partial S_P}{\partial c}
			\right\|_2^2.
		}
	\end{aligned}
	\label{eq:ident_inconsistency}
\end{equation}
Equation~\eqref{eq:ident_inconsistency} shows that different mask-translation errors can require incompatible spectral corrections, particularly for surfaces with strong spectral variations. 

In DAH-GS, spectral appearance is view-dependent and represented through  spherical harmonics. Thus, Eq.~\eqref{eq:ident_inconsistency} is an illustrative result under simplified assumptions.  In the full model, spectral variations across views remain coupled through the shared 3D Gaussian representation, providing additional constraints on the compensation of imaging-parameter errors.

\section{Additional Implementation Details}
\label{sec:supp_implementation}

\subsection{Imaging-Parameter Reparameterization}
\label{sec:supp_parameter_reparameterization}

To address the reference-frame ambiguity discussed in \cref{sec:Inherent_Ambiguities}, we recenter the frame-wise geometric corrections at 10k iterations. For $V$ training views, we compute
\begin{equation}
	\bar{\mathbf{t}}=\frac{1}{V}\sum_v\mathbf{t}_v,\quad
	\bar{\rho}=\frac{1}{V}\sum_v\rho_v,\quad
	\overline{\Delta\theta}=\frac{1}{V}\sum_v\Delta\theta_v.
	\label{eq:supp_parameter_means}
\end{equation}
The shared mask absorbs the mean translation and rotation using the warp defined in \cref{eq:mask_warp}, while the frame-wise parameters and reference dispersion angle are updated as
\begin{equation}
	\begin{aligned}
		\mathbf{t}_v&\leftarrow\mathbf{t}_v-\bar{\mathbf{t}},&
		\rho_v&\leftarrow\rho_v-\bar{\rho},\\
		\Delta\theta_v&\leftarrow\Delta\theta_v-\overline{\Delta\theta},&
		\theta_{\mathrm{ref}}&\leftarrow\theta_{\mathrm{ref}}+
		\overline{\Delta\theta}.
	\end{aligned}
	\label{eq:supp_parameter_absorption}
\end{equation}
This reparameterization transfers the common corrections into the shared parameters while keeping the frame-wise residuals centered around zero.

\subsection{Intensity Alignment and Evaluation}
\label{sec:supp_intensity_alignment}

To account for the global scale ambiguity discussed in \cref{sec:Inherent_Ambiguities}, we apply per-view intensity alignment solely for metric computation:
\begin{equation}
	\alpha_v=
	\frac{\operatorname{mean}(\mathbf{X}_v)}
	{\max(\operatorname{mean}(\hat{\mathbf{X}}_{v}^{\mathrm{out}}),\epsilon)}.
	\label{eq:supp_intensity_scale}
\end{equation}
This alignment removes the overall intensity-scale difference without altering the spatial structure or relative spectral distribution of the predictions. PSNR and SSIM are computed between $\alpha_v\hat{\mathbf{X}}_{v,c}^{\mathrm{out}}$ and $\mathbf{X}_v$, while SAM is computed from the unaligned predictions due to its invariance to positive scaling. We average SAM over pixels whose GT spectral norm exceeds 0.2 to exclude weak spectral signals. Importantly, the alignment is performed only during evaluation and does not provide GT information to the reconstruction process.

As shown in \cref{tab:supp_intensity_alignment_comparison}, per-view and per-scene alignment yield nearly identical results (30.93 vs. 30.92 dB), while percentile normalization achieves comparable performance (30.21 dB). These results suggest that reconstruction quality is relatively insensitive to the choice of intensity adjustment strategy. For consistent evaluation across methods, we adopt per-view intensity alignment for all quantitative comparisons, including the HSI-supervised NVS comparison in \cref{tab:hsi_nvs_comparison}.

\begin{table}[H]
    \centering
    \small
    \caption{Effect of intensity alignment and normalization.}
    \label{tab:supp_intensity_alignment_comparison}
    \setlength{\tabcolsep}{4pt}
    \renewcommand{\arraystretch}{1.0}
    \begin{tabular}{c|ccc}
        \toprule
        Setting & PSNR $\uparrow$ & SSIM $\uparrow$ & SAM $\downarrow$ \\
        \midrule
        1\%--99\% normalization & 30.21 & 0.918 & 6.33 \\
        Per-view alignment & 30.93 & 0.923 & 6.20 \\
        Per-scene alignment & 30.92 & 0.923 & 6.20 \\
        \bottomrule
    \end{tabular}
\end{table}

\subsection{Imaging Operators and Baseline Adaptation}
\label{sec:Implementation_of_Imaging_Operators}

\paragraph{Free-$\Phi$.}
We replace the shared 2D mask with a learnable $H\times W\times C$ modulation tensor, allowing each spectral band to have an independent spatial modulation map. The maps are shared across views and jointly optimized with the Gaussian representation. Each rendered spectral band is multiplied by its corresponding map before dispersion and spectral summation. This parameterization removes the constraint that all bands share a common coded aperture.

\paragraph{CASSI-PSF.}
We augment CASSI-Fixed with a learnable $5\times5$ spatial kernel for each spectral band, shared across views. A softmax over each kernel enforces nonnegative weights with unit sum. The rendered HSI is filtered by channel-wise convolution before coded-aperture modulation, dispersion, and spectral summation. The kernels are jointly optimized with the Gaussian representation, while the GT mask and dispersion parameters remain fixed.

\begin{table*}[!t]
	\centering
	\scriptsize
	\caption{Per-scene quantitative comparison on held-out test views under the 28-band setting. Results are averaged over 50 held-out views for each scene.}
	\label{tab:supp_per_scene_comparison}
	\setlength{\tabcolsep}{0.5pt}
	\renewcommand{\arraystretch}{0.95}
	\resizebox{\textwidth}{!}{%
		\begin{tabular}{c|ccc|ccc|ccc|ccc|ccc|ccc}
			\toprule
			\multirow{2}{*}{Method}
			& \multicolumn{3}{c|}{S1}
			& \multicolumn{3}{c|}{S2}
			& \multicolumn{3}{c|}{S3}
			& \multicolumn{3}{c|}{S4}
			& \multicolumn{3}{c|}{S5}
			& \multicolumn{3}{c}{S6} \\
			\cmidrule(lr){2-4}\cmidrule(lr){5-7}\cmidrule(lr){8-10}
			\cmidrule(lr){11-13}\cmidrule(lr){14-16}\cmidrule(lr){17-19}
			& PSNR $\uparrow$ & SSIM $\uparrow$ & SAM $\downarrow$
			& PSNR $\uparrow$ & SSIM $\uparrow$ & SAM $\downarrow$
			& PSNR $\uparrow$ & SSIM $\uparrow$ & SAM $\downarrow$
			& PSNR $\uparrow$ & SSIM $\uparrow$ & SAM $\downarrow$
			& PSNR $\uparrow$ & SSIM $\uparrow$ & SAM $\downarrow$
			& PSNR $\uparrow$ & SSIM $\uparrow$ & SAM $\downarrow$ \\
			\midrule
			GAP-TV+GS~\cite{yuan2016generalized}
			& 21.45 & 0.726 & 9.51
			& 21.69 & 0.739 & 10.00
			& 20.90 & 0.732 & 9.71
			& 21.93 & 0.747 & 9.91
			& 22.72 & 0.793 & 11.87
			& 21.52 & 0.739 & 13.96 \\
			LCTC+GS~\cite{chen2025lctc}
			& 28.18 & 0.911 & \underline{6.14}
			& 28.19 & 0.909 & 6.71
			& 28.77 & 0.915 & \textbf{6.14}
			& 28.70 & 0.894 & 6.82
			& 29.57 & 0.910 & 6.27
			& 28.55 & 0.907 & 7.10 \\
			DPU+GS~\cite{zhang2024dual}
			& 29.54 & 0.924 & 6.39
			& 29.83 & 0.927 & 6.59
			& 29.51 & \underline{0.926} & 6.36
			& 29.39 & \underline{0.917} & 6.92
			& 30.43 & \underline{0.925} & 6.22
			& 29.13 & 0.917 & 7.45 \\
			LRDUN+GS~\cite{huang2026lrdun}
			& \underline{29.88} & \underline{0.930} & \textbf{6.10}
			& \underline{29.98} & \textbf{0.930} & \underline{6.19}
			& \underline{29.72} & \textbf{0.928} & 6.29
			& \underline{29.61} & \textbf{0.921} & \textbf{6.50}
			& \underline{30.80} & \textbf{0.929} & \underline{5.84}
			& \underline{29.78} & \underline{0.924} & \underline{6.91} \\
			Ours
			& \textbf{31.39} & \textbf{0.931} & \textbf{6.10}
			& \textbf{31.23} & \underline{0.929} & \textbf{6.02}
			& \textbf{30.91} & 0.922 & \underline{6.23}
			& \textbf{30.16} & 0.916 & \underline{6.58}
			& \textbf{31.09} & 0.913 & \textbf{5.81}
			& \textbf{30.78} & \textbf{0.929} & \textbf{6.45} \\
			\midrule
			HSI+GS
			& 32.63 & 0.964 & 4.22
			& 32.84 & 0.967 & 4.17
			& 32.13 & 0.966 & 4.41
			& 32.05 & 0.965 & 4.45
			& 32.65 & 0.960 & 4.13
			& 32.58 & 0.966 & 4.73 \\
			\bottomrule
	\end{tabular}}
\end{table*}

\begin{figure*}[!t]
	\centering
	\includegraphics[width=1.0\linewidth]{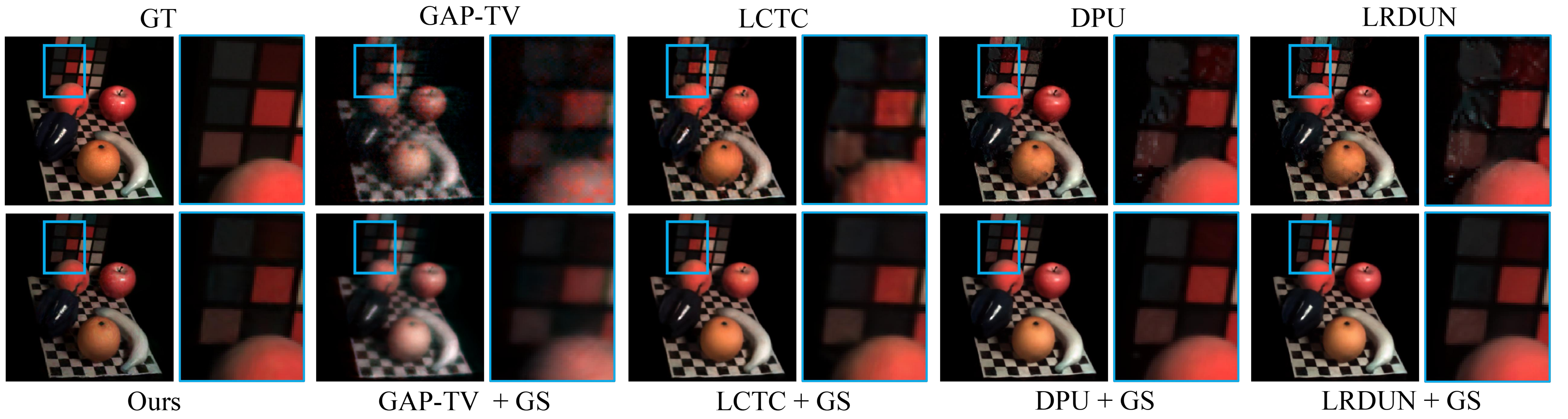}
	\caption{Qualitative comparison of single-frame and multi-view reconstruction under the 28-band setting. The top row shows the ground truth and single-frame reconstructions, while the bottom row shows multi-view reconstructions using hyperspectral Gaussian splatting.}
	\label{fig:2v1}
\end{figure*}

\paragraph{DERNN Adaptation.}
Our real CASSI system captures 27 spectral bands, whereas the pretrained DERNN~\cite{dong2024degradation} model expects 28 bands. Since the dispersion step is 2 pixels, we apply 2-pixel zero-padding to the measurement along the dispersion direction to match the expected input dimensions. We then reconstruct the measurements using the officially released pretrained weights.

\section{Additional Experimental Results}
\label{sec:supp_results}

This section provides additional experimental results, including per-scene comparisons (\cref{sec:Per_Scene_Results}) and the benefits of multi-view 3DGS modeling (\cref{sec:Benefits_of_Multi_view_Reconstruction}). We further investigate mask learning and residual calibration errors (\cref{sec:Residual_Error}), as well as cross-scene parameter transfer (\cref{sec:Cross_Scene}). Finally, we analyze the effects of spherical harmonic degree (\cref{sec:Effect_of_Spherical_Harmonic_Degree}) and optimization settings (\cref{sec:Sensitivity_to_Optimization_settings}).

\subsection{Per-Scene Results}
\label{sec:Per_Scene_Results}
Per-scene quantitative results are reported in \cref{tab:supp_per_scene_comparison}. DAH-GS achieves the highest PSNR among non-oracle methods across all six scenes, while obtaining the lowest or tied-lowest SAM in four scenes and the second-lowest in the remaining two. Although LRDUN+GS achieves higher SSIM in some scenes, these results demonstrate the consistent reconstruction quality and spectral fidelity of DAH-GS.

\subsection{Benefits of Multi-view Reconstruction}
\label{sec:Benefits_of_Multi_view_Reconstruction}

To evaluate the benefit of multi-view 3DGS modeling, we compare HSIs independently reconstructed from individual CASSI measurements with those rendered by 3DGS models trained on these reconstructions. Both are evaluated at the same 200 training viewpoints using the intensity alignment and metrics described in \cref{sec:supp_intensity_alignment}.

As shown in \cref{tab:supp_input_novel_comparison}, incorporating 3DGS consistently improves the reconstruction quality of all four single-frame methods. Notably, LRDUN achieves a 1.98 dB PSNR improvement, with SAM reduced from 7.21 to 6.28 degrees. Beyond improving input-view reconstruction, the learned 3D representations also enable hyperspectral synthesis at unseen viewpoints, as evaluated in the main paper (\cref{tab:two_stage_comparison}).

\begin{table}[!t]
    \centering
    \footnotesize
    \caption{Quantitative comparison of single-frame reconstruction and GS-based training-view rendering under the 28-band setting.}
    \label{tab:supp_input_novel_comparison}
    \setlength{\tabcolsep}{2pt}
\renewcommand{\arraystretch}{0.90}
    \begin{tabular}{c|cccccc}
        \toprule
        \multirow{2}{*}{Method}
        & \multicolumn{3}{c}{\shortstack{Single-frame Reconstruction\\(w/o GS)}}
        & \multicolumn{3}{c}{\shortstack{Training-view Rendering\\(w/ GS)}} \\
        \cmidrule(lr){2-4}\cmidrule(lr){5-7}
        & PSNR $\uparrow$ & SSIM $\uparrow$ & SAM $\downarrow$
        & PSNR $\uparrow$ & SSIM $\uparrow$ & SAM $\downarrow$ \\
        \midrule
        GAP-TV~\cite{yuan2016generalized}
        & 21.43 & 0.699 & 12.95 & 21.75 & 0.748 & 10.78 \\
        LCTC~\cite{chen2025lctc}
        & 27.16 & 0.863 & 8.70 & 27.95 & 0.881 & 6.83 \\
        DPU~\cite{zhang2024dual}
        & \textbf{29.05} & \textbf{0.892} & \underline{7.26}
        & 30.16 & \underline{0.926} & 6.67 \\
        LRDUN~\cite{huang2026lrdun}
        & \underline{28.53} & \underline{0.877} & \textbf{7.21}
        & \underline{30.51} & \textbf{0.931} & \underline{6.28} \\
        Ours
        & -- & --  & --  & \textbf{31.03} & 0.925 & \textbf{6.13} \\
        \midrule
        HSI (Oracle)
        & -- & --  & --  & 33.29 & 0.968 & 4.54 \\
        \bottomrule
    \end{tabular}
\end{table}

\subsection{Mask Learning and Calibration Errors}
\label{sec:Residual_Error}

Although the MSFA data have undergone standard flat-field correction (\cref{sec:supp_synthetic_dataset}), residual spatial response errors may remain in practice, and their GT is generally unavailable. Through joint optimization with the multi-view scene representation, DAH-GS can implicitly compensate for residual calibration errors through mask learning.  

To investigate this effect, we extract a spatial gain field from the mask learned by DAH-GS on S1 and incorporate it into other methods, keeping it fixed throughout optimization. Importantly, this gain field is estimated by DAH-GS itself.  Applying it to other methods therefore requires first running DAH-GS. As shown in \cref{tab:supp_spatial_gain}, the estimated gain improves PSNR by 0.16–0.84 dB for the four two-stage methods, and by 3.03 and 1.31 dB for CASSI-Fixed and HSI+GS, respectively. The improvement of HSI+GS, despite its direct supervision using captured HSIs, further supports the influence of residual spatial response errors in the MSFA data. These results demonstrate that the imaging parameters estimated by DAH-GS can be directly reused to improve other reconstruction pipelines.

We extend CASSI-Fixed with three learnable gain parameterizations: a radial gain field, a blockwise gain field with $16\times16$ pixel blocks, and a pixelwise gain field. The pixelwise gain is spatially smoothed into a 16×16 blockwise field for evaluation. These parameters are jointly optimized with the scene representation while keeping the calibrated mask fixed. As shown in \cref{tab:supp_learnable_gain}, the blockwise and pixelwise variants achieve performance comparable to DAH-GS, while the radial model is less effective. However, all three variants still require prior mask calibration, whereas DAH-GS achieves comparable performance through mask learning without explicit gain parameterization or prior mask calibration.

\begin{table}[t]
	\centering
	\footnotesize
	\caption{Effect of spatial gain estimated by DAH-GS.}
	\label{tab:supp_spatial_gain}
	\setlength{\tabcolsep}{1pt}
	\renewcommand{\arraystretch}{1.0}
	\begin{tabular}{c|ccc|ccc}
		\toprule
		\multirow{2}{*}{Method}
		& \multicolumn{3}{c|}{w/o Estimated Spatial Gain}
		& \multicolumn{3}{c}{w/ Estimated Spatial Gain} \\
		\cmidrule(lr){2-4}\cmidrule(lr){5-7}
		& PSNR $\uparrow$ & SSIM $\uparrow$ & SAM $\downarrow$
		& PSNR $\uparrow$ & SSIM $\uparrow$ & SAM $\downarrow$ \\
		\midrule
		GAP-TV+GS
		& 21.70 & 0.746 & 10.83
		& 21.86 & 0.750 & 10.84 \\
		LCTC+GS
		& 28.65 & 0.908 & 6.53
		& 29.39 & 0.911 & 6.51 \\
		DPU+GS
		& 29.64 & 0.922 & 6.65
		& 30.46 & 0.926 & 6.64 \\
		LRDUN+GS
		& 29.96 & 0.927 & 6.31
		& 30.80 & \textbf{0.930} & 6.31 \\

		CASSI-Fixed
		& 27.67 & 0.876 & 7.60
		& 30.70 & 0.919 & 6.41 \\
		HSI+GS
		& 32.48 & 0.965 & 4.35
		& 33.79 & 0.968 & 4.34 \\
		\midrule
		Ours
		& 28.26 & 0.918 & 6.20
		& \textbf{30.93} & 0.923 & \textbf{6.20} \\
		\bottomrule
	\end{tabular}
\end{table}

\begin{table}[t]
    \centering
    \footnotesize
    \caption{Comparison of learnable gain parameterizations.}
    \label{tab:supp_learnable_gain}
    \setlength{\tabcolsep}{3pt}
    \renewcommand{\arraystretch}{1.0}
    \begin{tabular}{cc|ccc}
        \toprule
        Method & \shortstack{Learnable Gain} & PSNR $\uparrow$ & SSIM $\uparrow$ & SAM $\downarrow$ \\
        \midrule
        \multirow{3}{*}{CASSI-Fixed} & Radial & 29.92 & 0.905 & 6.80 \\
        & Block & 30.96 & 0.923 & 6.25 \\
 		& Pixel & 31.01 & 0.923 & 6.21 \\
        \midrule
        Ours & -- & 30.93 & 0.923 & 6.20\\ 
        \bottomrule
    \end{tabular}
\end{table}

\subsection{Cross-Scene Parameter Transfer}
\label{sec:Cross_Scene}

\begin{figure}[t]
	\centering
	\includegraphics[width=\linewidth]{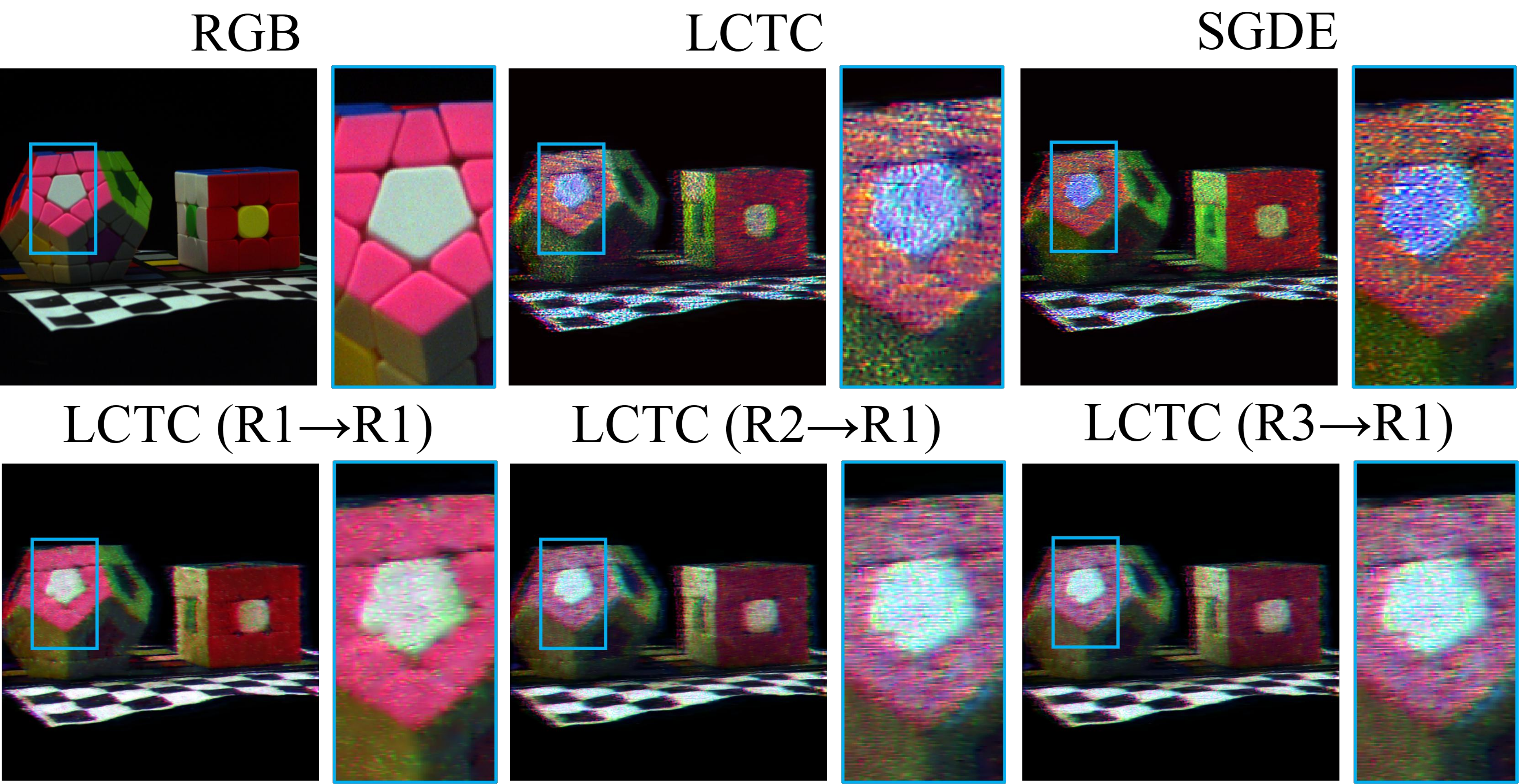}
	\caption{All HSI reconstructions are performed using LCTC on scene R1.
		LCTC~\cite{chen2025lctc} and SGDE~\cite{he2026sgde} use reference and SGDE-estimated parameters, respectively.
		Ri$\rightarrow$R1 denotes using parameters estimated by DAH-GS from scene Ri to reconstruct R1.}
	\label{fig:cross_scene}
\end{figure}

We further investigate the cross-scene transferability of the estimated imaging parameters, transferring only the global parameters without frame-wise perturbations. As shown in \cref{fig:cross_scene}, parameters estimated from R2 and R3 can still improve LCTC~\cite{chen2025lctc} reconstruction on R1 compared with SGDE, despite some degradation relative to R1→R1. This degradation may arise from geometric perturbations during multi-view acquisition, further motivating frame-wise degradation estimation.

\subsection{Effect of Spherical Harmonic Degree}
\label{sec:Effect_of_Spherical_Harmonic_Degree}
We investigate the effect of spherical harmonic (SH) degree on HNVS quality and computational cost. As shown in \cref{tab:supp_sh_degree}, increasing the SH degree from 0 to 3 improves PSNR from 30.17 to 30.93 dB, while storage increases from 2.06 to 13.33 MiB. The improvement becomes marginal beyond degree 2, with only a 0.15 dB PSNR gain from degree 2 to 3. Meanwhile, training time increases modestly from 6.24 to 6.97 minutes. We adopt degree 3 for its slightly better HNVS quality.

\begin{table}[H]
    \centering
    \footnotesize
    \caption{Effect of the spherical harmonic (SH) degree.}
    \label{tab:supp_sh_degree}
    \setlength{\tabcolsep}{1.8pt}
    \renewcommand{\arraystretch}{1.0}
    \begin{tabular}{c|ccccc}
        \toprule
        \shortstack{SH Degree} & \shortstack{PSNR$\uparrow$} & \shortstack{SSIM $\uparrow$} & \shortstack{SAM $\downarrow$} & \shortstack{Storage $\downarrow$} & \shortstack{Time $\downarrow$} \\
        \midrule
        0 & 30.17 & 0.910 & 6.49 & \textbf{2.06 MiB} & \textbf{6.24 min}\\
        1 & 30.45 & 0.915 & 6.29 & 4.36 MiB & 6.27 min\\
        2 & 30.78 & 0.921 & \textbf{6.20} & 8.04 MiB& 6.67 min\\
        3 & \textbf{30.93} & \textbf{0.923} & \textbf{6.20} & 13.33 MiB& 6.97 min\\
        \bottomrule
    \end{tabular}
\end{table}

\subsection{Sensitivity to Optimization Settings}
\label{sec:Sensitivity_to_Optimization_settings}

We investigate the effect of learning rates for the mask ($\eta_M$), translation ($\eta_t$), rotation ($\eta_\rho$), and dispersion-angle ($\eta_\theta$) parameters under small perturbations. As shown in \cref{tab:supp_learning_rates}, the performance is relatively stable over a range of learning rates, while excessively large learning rates for the mask and rotation parameters lead to noticeable degradation. We set $\eta_M=0.01$, $\eta_t=0.5$, $\eta_\rho=0.005$, and $\eta_\theta=0.005$ in all experiments.

Under no perturbations, we evaluate different initial values for the shared mask in \cref{tab:supp_mask_gain_settings}. DAH-GS achieves stable performance across mask initializations from 0.3 to 1.0, while zero initialization leads to substantial degradation. We adopt 0.5 as the default setting. We also investigate the block size and percentile used for spatial gain estimation, adopting $16\times16$ pixel blocks and the 85th percentile by default.

\begin{table}[H]
    \centering
    \footnotesize
	\caption{Effect of learning rates for the learnable imaging parameters. Bold values indicate the learning rates used in all experiments. Results are evaluated under small frame-wise perturbations.}
    \label{tab:supp_learning_rates}
    \setlength{\tabcolsep}{4pt}
    \renewcommand{\arraystretch}{0.90}
    \begin{tabular}{c|cccccc}
        \toprule
        $\eta_{\mathbf{M}}$ & 0.001 & 0.005 & \textbf{0.01} & 0.05 & 0.1 & 0.5 \\
        PSNR $\uparrow$ & 29.78 & 30.42 & 30.43 & 22.64 & 17.92 & 9.76 \\
        SAM $\downarrow$ & 6.93 & 6.55 & 6.46 & 11.02 & 15.11 & 21.27 \\
        \cmidrule(lr){1-7}
        $\eta_{\mathbf{t}}$ & 0.001 & 0.005 & 0.01 & 0.05 & 0.1 & \textbf{0.5} \\ 
        PSNR $\uparrow$ & 26.49 & 29.87 & 30.37 & 30.42 & 30.44 & 30.43 \\
        SAM $\downarrow$ & 7.86 & 6.64 & 6.49 & 6.49 & 6.50 & 6.46 \\
        \cmidrule(lr){1-7}
        $\eta_{\rho}$ & 0.001 & \textbf{0.005} & 0.01 & 0.05 & 0.1 & 0.5 \\
        PSNR $\uparrow$ & 30.43 & 30.43 & 30.44 & 21.24 & 19.86 & 20.02 \\
        SAM $\downarrow$ & 6.50 & 6.46 & 6.47 & 13.37 & 14.47 & 13.49 \\
        \cmidrule(lr){1-7}
        $\eta_{\theta}$ & 0.001 & \textbf{0.005} & 0.01 & 0.05 & 0.1 & 0.5 \\
        PSNR $\uparrow$ & 30.43 & 30.43 & 30.43 & 30.41 & 30.34 & 24.74 \\
        SAM $\downarrow$ & 6.48 & 6.46 & 6.50 & 6.49 & 6.49 & 12.83 \\
        \bottomrule
    \end{tabular}
\end{table}

\newpage

\begin{table}[H]
    \centering
    \footnotesize
	\caption{Sensitivity to mask initialization and spatial gain extraction settings under the no-perturbation setting. Default values are highlighted in bold.}
    \label{tab:supp_mask_gain_settings}
    \setlength{\tabcolsep}{4pt}
    \renewcommand{\arraystretch}{0.90}
    \begin{tabular}{c|cccccc}
        \toprule
        Mask Init. & 0.0 & 0.3 & \textbf{0.5} & 0.7 & 0.9 & 1.0 \\
        PSNR $\uparrow$ & 22.53 & 30.84 & 30.92 & 30.93 & 30.91 & 30.91 \\
        SAM $\downarrow$ & 10.91 & 6.25 & 6.20 & 6.20 & 6.20 & 6.12 \\
        \cmidrule(lr){1-7}
        Block Size & 2 & 4 & 8 & \textbf{16} & 32 & 64 \\
        PSNR $\uparrow$ & 16.69 & 26.20 & 30.69 & 30.93 & 30.86 & 30.45 \\
        SAM $\downarrow$ & 6.21 & 6.23 & 6.22 & 6.20 & 6.20 & 6.21 \\
        \cmidrule(lr){1-7}
        Percentile & 45 & 55 & 65 & 75 & \textbf{85} & 95 \\
        PSNR $\uparrow$ & 15.74 & 23.19 & 29.79 & 30.84 & 30.93 & 30.89 \\
        SAM $\downarrow$ & 6.21 & 6.22 & 6.21 & 6.20 & 6.20 & 6.22 \\
        \bottomrule
    \end{tabular}
\end{table}

\end{document}